\documentclass[draft]{agujournal2025}
\usepackage{url}
\usepackage{soul}
\usepackage{graphicx}
\usepackage{tabularx}
\usepackage{makecell}
\usepackage{color}
\usepackage{amsmath,amsfonts,amssymb,mathtools}
\usepackage{multirow}
\usepackage{xcolor}
\usepackage{caption}
\usepackage{subcaption}
\usepackage{float}
\usepackage{booktabs}
\usepackage{siunitx}
\usepackage{adjustbox} 
\usepackage[noabbrev]{cleveref}
\usepackage{algorithm,algpseudocode}

\begin{document}

\journalname{Water Resources Research}

\title{Physics-Informed Neural Networks for Field-Scale Groundwater Flow in Heterogeneous Aquifers: Multi-Scale Fourier Features and a Head–Stream Function Formulation}

\authors{%
  Yifei Zong\affil{1,2},
  Alexandre M. Tartakovsky\affil{2,3}
}

\affiliation{1}{School of Water Conservancy and Transportation, Zhengzhou University, Zhengzhou, Henan, China}
\affiliation{2}{Department of Civil and Environmental Engineering, University of Illinois Urbana-Champaign, Urbana, IL, USA}
\affiliation{3}{Pacific Northwest National Laboratory, Richland, WA, USA}

\correspondingauthor{Yifei Zong}{yifeizong@outlook.com}

\authorrunninghead{Zong and Tartakovsky}
\titlerunninghead{Neural network solvers for field-scale aquifer flow}

\keypoints%
  {Spectral bias and strong-form physics residuals hinder neural networks in modeling groundwater flow in highly heterogeneous aquifers}
  {Multi-scale learnable Fourier feature embedding and a mass-conserving head--stream function formulation address these challenges}
  {On the field-scale Hanford Site problem, the head--stream function formulation cuts head errors 90-fold versus strong-form network training}

\maketitle

\begin{abstract}
Physics-informed neural networks (PINNs) embed governing equations in neural-network training, providing a mesh-free framework for groundwater simulation and inversion. However, subsurface applications have focused largely on synthetic problems, and PINN accuracy on strongly heterogeneous, field-scale aquifer models remains uncertain. We identify two error mechanisms that intensify as the correlation length of the conductivity field decreases. First, spectral bias limits the ability of standard networks to resolve fine-scale conductivity variations; we mitigate this bias using a multi-scale network with learnable Fourier features. Second, the strong-form PINN loss exhibits frequency error bias: because its residual contains second derivatives of the head, it penalizes fine-scale head errors far more strongly than the large-scale errors that control regional flow. When a network leaves this fine-scale residual unresolved, the residual can dominate the loss and large-scale head errors can persist. To address this issue, we introduce the head--stream function PINN (HSF-PINN), in which the Darcy flux is represented as the curl of a stream function. Mass conservation and all Dirichlet and Neumann boundary conditions therefore hold by construction. The HSF-PINN loss involves only first derivatives and provides energy-norm measures of the head and flux errors. On a groundwater flow model of the $1{,}517$~km$^2$ Hanford Site, with a transmissivity contrast of approximately $9\times10^5$, the HSF-PINN reduces the head root-mean-square error from $2.29$~m for the strong-form PINN to $0.025$~m under identical training budgets, and reduces the relative $\ell^2$ flux error from $1.53$ to $0.14$. These results demonstrate that addressing both biases enables accurate PINN solutions of a strongly heterogeneous, field-scale flow problem, supporting further development toward site-specific inverse and uncertainty quantification problems.

\begin{plainlanguagesummary}
Physics-informed neural networks (PINNs) combine physical laws with observations to simulate groundwater flow without requiring a computational mesh. So far, they have mainly been tested on simplified synthetic problems. We identify two difficulties that arise in strongly heterogeneous aquifers. First, standard networks struggle to represent aquifer properties that vary rapidly in space. Second, their usual training objective emphasizes small-scale errors and can overlook broad errors in groundwater levels that control regional flow. We address these difficulties using a network that learns which spatial scales to represent and a new head--stream function formulation that conserves water mass exactly while measuring errors in both groundwater levels and flow. In a field-scale model of the Hanford Site in Washington State, the new formulation reduces the root-mean-square error in groundwater level from $2.29$~m to $0.025$~m and lowers the flow error by approximately tenfold. These results support further development of PINNs for estimating aquifer properties from field measurements.
\end{plainlanguagesummary}
\end{abstract}

\section{Introduction}

Flow and transport processes in real-world subsurface systems are governed by partial differential equations (PDEs) whose parameters (e.g., transmissivity) vary spatially over several orders of magnitude and across a broad range of spatial scales. Groundwater models must accurately resolve this heterogeneity, as these parameter variations can create preferential flow pathways and low-velocity zones that strongly influence contaminant fate and transport, plume spreading, and breakthrough-curve tailing \cite{zinn2003good, zheng2011lessons, illman2012sandbox, ren2022evaluating, yin2023competitive}. Delineating site-specific groundwater flow patterns and predicting solute transport therefore require reliable characterization of the hydraulic conductivity field and an accurate solution of the flow equation on that field \cite{zinn2003good, alcolea2008regularized}. The characterization of the conductivity field from head and solute concentration data is a central inverse problem in subsurface hydrology with a long history \cite{carrera2005inverse, franssen2009comparison, zhou2014inverse}.

This motivates modeling frameworks that can represent heterogeneous parameter fields, solve the governing flow equations, and incorporate observations within a consistent formulation. Physics-informed neural networks (PINNs) \cite{raissi2019physics} provide one such framework by embedding governing equations directly into the training of deep neural networks (DNNs). The PINN method is mesh-free, and because data misfits enter the same loss as the physics, PINNs have been applied to inverse parameter estimation and data assimilation tasks across a range of hydrogeological settings \cite{tartakovsky2020physics, he2020physics, depina2022application, zong2023improved}. These applications assume that PINNs can accurately solve the forward problem for the aquifer of interest, which has not yet been demonstrated for real-world aquifers. Most subsurface PINN studies consider synthetic aquifers with simple geometries and boundary conditions. A recent review of groundwater applications likewise notes that PINNs remain largely limited to proof-of-concept demonstrations using synthetic data \cite{ma2026physics}. In this work, we identify two challenges that grow with the heterogeneity of field-scale aquifers and prevent PINNs from solving such forward problems: spectral bias in the network representing the conductivity field and frequency error bias in the strong-form Darcy flow residual coupling conductivity to the head. We introduce a method to address each challenge and evaluate them on a field-scale aquifer.

The first challenge arises when a fully connected neural network trained by gradient descent preferentially fits the low-frequency content of its target and resolves high-frequency content slowly, if at all, a phenomenon known as the \emph{spectral bias}, or frequency principle \cite{rahaman2019spectral, cao2019towards, xu2019frequency}. The neural tangent kernel (NTK) theory attributes the spectral bias to the eigenspectrum of the network training dynamics \cite{jacot2018neural, tancik2020fourier}. This is one of several obstacles to deploying PINNs beyond simplified or synthetic benchmarks \cite{karniadakis2021physics}. A real-world subsurface problem often involves a highly heterogeneous parameter field whose correlation length is very small relative to its domain size, which is challenging for DNNs to learn. To understand this, consider a 1D log-normal parameter field whose logarithm is a Gaussian random process with a squared-exponential covariance model,
\begin{align}
    \mathrm{cov}(x, x') = \sigma^2 \exp\!\left(-\frac{\|x-x'\|^2}{\gamma^2}\right), \quad x \in [0, L]
\end{align}
where $\sigma^2$ and $\gamma$ are the variance (energy) and correlation length of the parameter field, respectively, and $L$ is the domain extent. With $\tilde{x} = x/L$ and $\tilde{\gamma} = \gamma/L$, we have the equivalent dimensionless covariance
\begin{align}\label{eq:normalized_cov}
    \mathrm{cov}(\tilde{x}, \tilde{x}') = \sigma^2
    \exp\!\left(-\frac{\|\tilde{x}-\tilde{x}'\|^2}{\tilde{\gamma}^2}\right), \quad \tilde x \in [0, 1]
\end{align}
Increasing the domain size $L$ or decreasing the correlation length $\gamma$ drives $\tilde{\gamma} \to 0$, shifting the energy of the target field toward the high-frequency regime that neural networks are known to struggle with. Field analyses frequently report parameter field correlation lengths that are orders of magnitude smaller than the domain extent, e.g., meters versus kilometers \cite{hess1992large, rehfeldt1992field, woodbury2000full, chen2012threedimensional, van2023estimating}. \citeA{he2020physics} demonstrated that the network size required to represent a conductivity field grows exponentially as the correlation length decreases, even though their analysis only explored values down to $\tilde{\gamma} = 0.1$.

Several remedies for spectral bias exist. Fourier feature embeddings \cite{tancik2020fourier} transform input physical coordinates into a set of sinusoidal basis functions, reshaping the network's NTK into a kernel of tunable bandwidth. Multi-scale DNNs \cite{liu2020msdnn} apply scaling to the physical coordinates, effectively converting high-frequency approximation into a set of lower-frequency learning tasks. DNNs with periodic activation functions such as SIREN \cite{sitzmann2020siren} and FINER \cite{liu2024finer} replace conventional nonlinearities with sinusoids, which are shown to improve representation of high-frequency signals and their derivatives. Combined with PINNs, some of these strategies have proven effective on preliminary benchmark problems. For example, Fourier-feature PINNs are used for the one-dimensional linear Boltzmann equation \cite{huhn2023ffpinnrad}, and for seismic multi-frequency wavefield reconstruction \cite{song2023simulating}. However, all these methods require choosing the frequency scale, or an equivalent frequency hyperparameter by trial and error. For a site-scale conductivity field, the appropriate scale is not known in advance, and each trial requires a complete training run. We therefore learn the frequency scale together with the network weights. This idea was first used in the learnable Fourier feature mappings of \citeA{li2021learnablefourier}, which replace fixed encodings with trainable ones coupled to a lightweight network. Furthermore, we extend the learnable Fourier feature networks to a multi-scale architecture. This is useful because the frequency bandwidth of a highly heterogeneous field is wide, so a single frequency scale may bias the network towards one part of the spectrum. Learning the frequency scale is also expected to benefit inverse problems, in which the bandwidth of the unknown field is itself the object of inference and sparse observations provide little information against which to tune it. However, we leave this application to future work.

Accurately representing the parameter field is necessary but does not, by itself, guarantee an accurate flow solution. A second challenge arises from how the parameter and state fields are coupled through the governing-equation residual in the PINN loss. For groundwater flow, the strong-form residual introduces gradients of the hydraulic conductivity and second derivatives of the hydraulic head. Although the head is typically smoother than the conductivity field, its curvature can become increasingly large and oscillatory as $\gamma$ decreases. Because differentiation amplifies high-wavenumber components, the strong-form residual is much more sensitive to small-scale head errors than to large-scale errors of comparable $L^2$ magnitude. If the head network has insufficient resolution, part of the fine-scale residual therefore remains irreducible. Even with sufficient capacity, learning these rapidly varying components can make optimization very difficult. Consequently, as the conductivity becomes rougher, minimization of strong-form residual can increasingly lead to large-scale head error and departs from the true solution. Thus, a smaller strong-form residual need not imply a more accurate head field. This observation is related to, but distinct from, the operator-preconditioning analysis of \citeA{deryck2024operator}, who showed that the convergence rate of gradient descent on PINN losses is governed by the conditioning of the Hermitian square of the differential operator. Their analysis concerns how fast training approaches the minimizer; ours concerns where the minimizer lies when the head network cannot resolve the fine-scale curvature induced by a rough conductivity field. Better conditioning or a different optimizer accelerates convergence to the same biased minimizer, whereas the bias we identify is removed only by changing the form of the loss.

To address this frequency error bias, we propose the head--stream function PINN (HSF-PINN), whose loss is the conductivity-weighted least-squares residual of Darcy's law in the first-order system for the hydraulic head and Darcy flux. The flux is represented using a stream function, a classical tool in groundwater hydrology for constructing flow nets and delineating migration paths \cite{frind1985dual}. Related mixed formulations have been proposed for heterogeneous media \cite{rezaei2022mixed,lyu2022mim}. These formulations penalize the residuals of both the flux relation and the mass-balance equation at collocation points where conductivity values are available. In the HSF-PINN, mass is conserved exactly because the flux is represented as the curl of the stream function, and both Dirichlet and Neumann boundary conditions are imposed by construction, so Darcy's law is the only equation remaining in the loss. Moreover, the loss can be evaluated at arbitrary locations throughout the domain, keeping it as a mesh-free method. The formulation requires only first derivatives of the networks, and contains no loss weights to tune.

Our main contributions are summarized as follows:
\begin{itemize}
  \item We identify two sources of PINN failure as the effective correlation length of the parameter field decreases: spectral bias in the network representing the parameter field and frequency error bias in the strong-form PINN residual coupling the parameter to the head.
  \item We propose a multi-scale network with learnable Fourier feature embeddings for representing highly heterogeneous parameter fields. In the regression of parameter fields, it reduces the error of a conventional fully connected network by a factor of $28$ at the shortest correlation length.
  \item We propose the HSF-PINN, which uses a second network to represent the stream function, whose curl gives the Darcy flux. The HSF-PINN loss measures the head error in a first-order norm that is much less sensitive to fine-scale errors than the strong-form residual; the formulation ensures exact mass conservation and imposes Dirichlet and Neumann boundary conditions by construction.
    \item We evaluate the proposed methods on the Hanford Site flow model (Section~\ref{sec:hanford}). The Hanford model has an irregular boundary and five internal voids, with transmissivity varying by a factor of approximately $9\times10^5$. The HSF-PINN reaches a head RMSE of $0.025$~m, in contrast to a head RMSE of $2.29$~m of the strong-form PINN with adaptive loss weighting. 
\end{itemize}

The paper is organized as follows. Section~2 reviews the PINN method and analyzes the spectral bias of the parameter network and the frequency error bias of the strong-form PDE residual. Section~3 presents the methods of multi-scale learnable Fourier feature network and the HSF-PINN. Section~4 reports the three numerical cases: regression of synthetic log-conductivity fields with different correlation lengths, groundwater flow in synthetic aquifers with these fields, and a site-derived problem at the Hanford Site. Discussions and conclusions are given in Section~5. 

\section{Background}

In this section, we briefly review the PINN method and demonstrate challenges in applying the standard PINNs to real-world groundwater flow problems. We start with the following boundary value problem:
\begin{align}
 \mathcal{L}(u(\mathbf{x}),y(\mathbf{x})) &= 0 \quad \mathbf{x} \in \Omega , \label{eq:general_pde} \\
 \mathcal{B}(u(\mathbf{x}),y(\mathbf{x})) &= g(\mathbf{x}) \quad \mathbf{x} \in \partial\Omega ,  \label{eq:general_pde_bc} 
\end{align}
where $\mathcal{L}$ is the partial differential operator, $\mathcal{B}$ is the boundary operator, $\Omega \subseteq \mathbb{R}^d$ ($d \in \{1, 2, 3\}$) is the computational domain, $\partial\Omega$ is the domain boundary, $\mathbf{x} \in \Omega$ is the vector of spatial coordinates, $u(\mathbf{x})$ is the PDE state variable (e.g., hydraulic head), $y(\mathbf{x})$ is the space-dependent PDE parameter (e.g., log hydraulic conductivity), and $g(\mathbf{x})$ is the boundary condition.  In the forward problem, the goal is to predict $u$ given $y$ and the prescribed boundary conditions. In the inverse problem,  the objective is to estimate $y$ (or jointly with $u$) from measurements of these variables. For serving real-world subsurface inversion and data-assimilation tasks, the PINN method must first reliably solve the forward problem, which is the main target of this paper. 

\subsection{A primer on the PINN method for solving PDEs}

Here, we introduce the standard PINN method for the forward PDE problems defined by Eqs.~\eqref{eq:general_pde}--\eqref{eq:general_pde_bc}. Following \citeA{tartakovsky2020physics} and \citeA{zong2023improved}, we approximate the spatially varying PDE parameter $y(\mathbf{x})$ and state variable $u(\mathbf{x})$ using separate DNNs:
\begin{equation}\label{eq:nn_def}
y(\mathbf{x}) \approx \hat{y}(\mathbf{x}; \boldsymbol\theta_y) \coloneqq \mathcal{NN}_y(\mathbf{x}; \boldsymbol\theta_y), \quad
u(\mathbf{x}) \approx \hat{u}(\mathbf{x}; \boldsymbol\theta_u) \coloneqq \mathcal{NN}_u(\mathbf{x}; \boldsymbol\theta_u), 
\end{equation}
where $\boldsymbol\theta_u$ and $\boldsymbol\theta_y$ collect the trainable weights and biases of both networks, respectively. A single DNN with parameter and state as outputs is also possible, but tends to complicate training because the state and parameter fields can differ markedly in their properties, particularly for dissipative systems.

Substituting the network approximations $\hat{u}$ and $\hat{y}$ into Eqs.~\eqref{eq:general_pde} and~\eqref{eq:general_pde_bc} yields the PDE and boundary residuals
\begin{align}\label{eq:pde_residual}
  \mathcal{R}_L(\mathbf{x}_r;\boldsymbol\theta_u,\boldsymbol\theta_y)
  &\coloneqq \mathcal{L}(\hat{u}(\mathbf{x}_r;\boldsymbol\theta_u),\hat{y}(\mathbf{x}_r;\boldsymbol\theta_y)), \\
  \mathcal{R}_B(\mathbf{x}_b;\boldsymbol\theta_u,\boldsymbol\theta_y)
  &\coloneqq \mathcal{B}(\hat{u}(\mathbf{x}_b;\boldsymbol\theta_u),\hat{y}(\mathbf{x}_b;\boldsymbol\theta_y))-g(\mathbf{x}_b),
\end{align}
where $\mathbf{x}_r$ and $\mathbf{x}_b$ are collocation points for evaluating the residuals. Derivatives here are computed by automatic differentiation of the network outputs with respect to the inputs \cite{baydin2018automaticdifferentiationmachinelearning}.

For the forward problem, the parameter $y$ is known, so $\hat{y}$ is trained by minimizing the mean-square loss
\begin{align}\label{eq:mse_loss}
    \min_{\boldsymbol\theta_y} L_y(\boldsymbol\theta_y)
    \coloneqq \frac{1}{N_y}\sum_{i=1}^{N_y}
    \left[y^{(i)}-\hat{y}(\mathbf{x}_y^{(i)};\boldsymbol\theta_y)\right]^2
\end{align}
over the training dataset $\{\mathbf{x}^{(i)}_y,y^{(i)}\}_{i=1}^{N_y}$, with $N_y$ large enough for $\hat{y}$ to approximate $y$ with negligible error. The state network $\hat{u}$ is then trained with the following loss while the parameters $\boldsymbol\theta_y^*$ obtained from Eq.~\eqref{eq:mse_loss} are held fixed:
\begin{align}\label{eq:pinn_loss_forward}
 \min_{\boldsymbol\theta_u} 
 L_{\text{fwd}}(\boldsymbol\theta_u)\coloneqq
 \frac{\lambda_r}{N_r}\sum_{i=1}^{N_r}
 \mathcal{R}_L(\mathbf{x}^{(i)}_r;\boldsymbol\theta_u,\boldsymbol\theta_y^*)^2
 +\frac{\lambda_b}{N_b}\sum_{i=1}^{N_b}
 \mathcal{R}_B(\mathbf{x}^{(i)}_b;\boldsymbol\theta_u,\boldsymbol\theta_y^*)^2.
\end{align}
The weights $\lambda_r$ and $\lambda_b$ control the relative contributions of the two residual terms. PINN accuracy is sensitive to this weighting, whose selection remains an active research topic. Adaptive schemes update the weights during training using, for example, loss-term gradient magnitudes \cite{wang2021understanding}, neural-tangent-kernel analysis \cite{wang2022NTK}, or inverse Dirichlet weighting based on subloss gradient variance \cite{maddu2022inverse}. In this study, we use the inverse Dirichlet weighting method for balancing standard PINN loss. 


\subsection{PINN Challenge 1: spectral bias}

\subsubsection{Theoretical basis}
We use the NTK framework to explain why standard DNNs become increasingly difficult to train on short-correlation parameter fields within a practical training budget. This representation limitation helps explain the failure of PINNs on the associated forward and inverse PDE problems. In the limit of an infinitesimally small learning rate, full-batch gradient descent admits a continuous-time description known as gradient flow \cite{elkabetz2021continuous}. For learning the parameter field $y(\mathbf{x})$ using the mean-square loss~\eqref{eq:mse_loss} on the dataset $\{(\mathbf{x}^{(i)},y^{(i)})\}_{i=1}^{N_y}$, the parameters $\boldsymbol\theta_y$ evolve according to
\begin{align}\label{eq:ntk_dynamics_weight}
    \frac{d\boldsymbol\theta_y(t)}{dt}
    =-\nabla_{\boldsymbol\theta_y}L_y(\boldsymbol\theta_y)
    =-\nabla_{\boldsymbol\theta_y}\hat{\mathbf{y}}^{\top}\,
    \nabla_{\hat{\mathbf{y}}}L_y(\boldsymbol\theta_y).
\end{align}
To simplify the notation, the factor $1/N_y$ in the MSE is absorbed into the time and learning-rate scales below. The output Jacobian and loss gradient are then
\begin{align}
\nabla_{\boldsymbol\theta_y}\hat{\mathbf{y}} =
    \begin{bmatrix}
     \text{---} & \dfrac{\partial \hat{y}(\mathbf{x}^{(1)};\boldsymbol\theta_y)}{\partial \boldsymbol\theta_y} & \text{---} \\
      & \vdots & \\
     \text{---} & \dfrac{\partial \hat{y}(\mathbf{x}^{(N_y)};\boldsymbol\theta_y)}{\partial \boldsymbol\theta_y} & \text{---}
    \end{bmatrix},
    \qquad
    \nabla_{\hat{\mathbf{y}}}L_y(\boldsymbol\theta_y) =
    2\begin{bmatrix}
    \hat{y}(\mathbf{x}^{(1)};\boldsymbol\theta_y)-y^{(1)} \\
    \vdots \\
    \hat{y}(\mathbf{x}^{(N_y)};\boldsymbol\theta_y)-y^{(N_y)}
    \end{bmatrix}.
    \label{eq:dL_dy}
\end{align}
Here, $\nabla_{\boldsymbol\theta_y}\hat{\mathbf{y}}\in\mathbb{R}^{N_y\times N_{\theta_y}}$ is the Jacobian of the network outputs with respect to the parameters, and $\nabla_{\hat{\mathbf{y}}}L_y(\boldsymbol\theta_y)\in\mathbb{R}^{N_y\times1}$ is the loss gradient with respect to the outputs. Applying the chain rule gives
\begin{align}\label{eq:ntk_dynamics_function}
    \frac{d\hat{\mathbf{y}}}{dt}
    =-\nabla_{\boldsymbol\theta_y}\hat{\mathbf{y}}\,
    \nabla_{\boldsymbol\theta_y}\hat{\mathbf{y}}^{\top}\,
    \nabla_{\hat{\mathbf{y}}}L_y(\boldsymbol\theta_y)
    =-\mathbf{K}(\boldsymbol\theta_y)\,
    \nabla_{\hat{\mathbf{y}}}L_y(\boldsymbol\theta_y),
\end{align}
where
\begin{equation}
    \mathbf{K}(\boldsymbol\theta_y)
    =\nabla_{\boldsymbol\theta_y}\hat{\mathbf{y}}\,
    \nabla_{\boldsymbol\theta_y}\hat{\mathbf{y}}^{\top}
    \in\mathbb{R}^{N_y\times N_y}
\end{equation}
is the NTK evaluated on the training inputs. It depends on the network architecture, weights, and input locations, but not on the target values.

In the infinite-width limit, $\mathbf K$ remains constant during training \cite{jacot2018neural,lee2019wide}, reducing Eq.~\eqref{eq:ntk_dynamics_function} to a linear ODE. Although this limit is never attained in practice, it provides a useful approximation for sufficiently wide networks. For constant $\mathbf K$, the solution is
\begin{align}\label{eq:ntk_solution}
\hat{\mathbf y}(t)
=\mathbf y+\exp(-2\mathbf K t)
\bigl(\hat{\mathbf y}_0-\mathbf y\bigr),
\end{align}
where $\mathbf y=[y^{(1)},\dots,y^{(N_y)}]^{\top}$ and $\hat{\mathbf y}_0$ is the network output at initialization.

Because $\mathbf K$ is symmetric positive semi-definite, it admits the eigendecomposition $\mathbf K=\mathbf Q\boldsymbol\Lambda\mathbf Q^\top$, where $\boldsymbol\Lambda=\mathrm{diag}(\lambda_i)$ and $\lambda_i\geq0$. The prediction error therefore evolves independently in the NTK eigenbasis:
\begin{align}\label{eq:mode_decay}
\hat{\mathbf{y}}(t)-\mathbf{y}
=\sum_{i=1}^{N_y}e^{-2\lambda_i t}\,\alpha_i\,\mathbf q_i,
\end{align}
where $\mathbf q_i$ is the $i$th eigenvector and $\alpha_i=\mathbf q_i^\top(\hat{\mathbf y}_0-\mathbf y)$ is the corresponding projection of the initial error.

Each error component decays exponentially at a rate determined by its eigenvalue, so modes associated with larger eigenvalues are learned first. For standard fully connected networks, NTK eigenvectors representing high-frequency target variations are typically associated with small eigenvalues \cite{WANG2021eigenvector}. Their error components therefore decay slowly and may remain substantial within a practical training budget. Because short-correlation parameter fields contain substantial high-frequency energy, they become increasingly difficult for standard DNNs to recover.


\subsubsection{A demonstrative numerical analysis for spectral bias}\label{sec:ntk_numerical_example}

We now illustrate the spectral bias through a numerical analysis in which wide DNNs are trained to learn spatially correlated hydraulic conductivity fields with varying correlation length. Consider the square domain $\Omega=[0,L]^2$, where $L = 0.5$ and the domain is discretized with a uniform $128\times128$ grid. We express spatial frequency in terms of the wavenumber $k$, measured in cycles per domain length, so that a mode with wavenumber $k$ completes $k$ cycles across the domain. The grid therefore resolves wavenumbers up to the Nyquist limit $k=64$.

The log-conductivity fields $y=\ln K$ are modeled as stationary random fields with mean $-3$ and isotropic squared-exponential covariance
\begin{align}
C_\gamma(x_1,x_2,x'_1,x'_2)
=
\sigma^2
\exp\!\left[
-\frac{(x_1-x_1')^2}{\gamma^2}
-\frac{(x_2-x_2')^2}{\gamma^2}
\right],
\label{eq:separable_rbf_kernel}
\end{align}
where variance $\sigma^2=0.81$. We consider five correlation lengths  $\gamma\in\{0.5,0.2,0.1,0.05,0.02\}$, representing fields of increasing heterogeneity.

\begin{figure}[!h]
    \centering
    \hfill
    \begin{subfigure}[b]{0.49\textwidth}
        \centering
        \includegraphics[width=\textwidth]{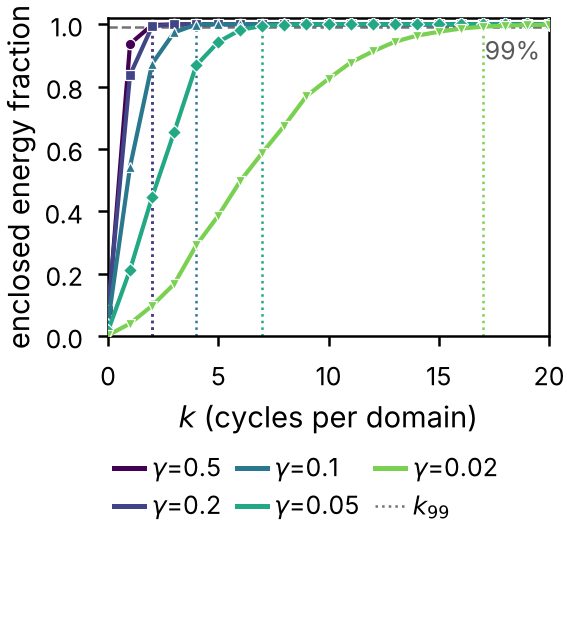}
        \caption{}
        \label{fig:cumulative_energy}
    \end{subfigure}
    \hfill
     \begin{subfigure}[b]{0.49\textwidth}
        \centering
        \includegraphics[width=\textwidth]{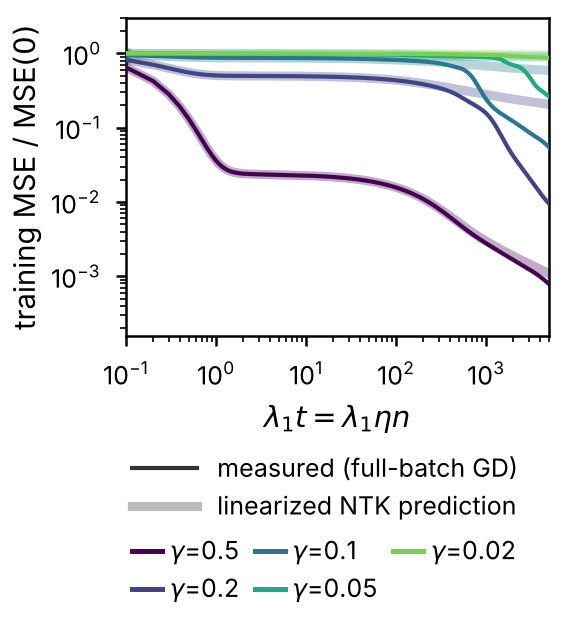}
        \caption{}
        \label{fig:train_vs_ntk}
    \end{subfigure}
    \caption{ (a) Enclosed energy fraction as a function of $k$ for log-conductivity fields at different $\gamma$. (b) Measured DNN training dynamics versus the linearized NTK prediction for log-conductivity field learning at different $\gamma$. $\eta$ is the learning rate. }
    \label{fig:covariance_and_ntk_eigenvalues}
\end{figure}

Covariance~\eqref{eq:separable_rbf_kernel} admits a power spectral density (PSD) in the infinite frequency domain through the Fourier transform
\begin{align}
S(k_1, k_2)
=
\frac{\sigma^2\pi\gamma^2}{L^2}
\exp\!\left[
-\pi^2\left(\frac{\gamma}{L}\right)^2
(k^2_1 + k^2_2)
\right],
\end{align}
which integrates over the frequency domain to $\sigma^2$. The fraction of the total energy contained within the disk of radial wavenumber $\tilde{k}=\sqrt{k_1^2+k_2^2}$ is
\begin{align}
F_\gamma(\tilde{k})
=
\frac{\int_{|\mathbf{k}'|\leq\tilde{k}}S(\mathbf{k}')\,d\mathbf{k}'}
{\int_{\mathbb{R}^2}S(\mathbf{k}')\,d\mathbf{k}'}
=
1-\exp\!\left[
-\pi^2\left(\frac{\gamma}{L}\right)^2\tilde{k}^2
\right].
\end{align}
Figure~\ref{fig:cumulative_energy} shows $F_\gamma(\tilde{k})$ for the five correlation lengths. Decreasing $\gamma$ broadens the frequency spectrum and shifts a larger fraction of the energy toward high wavenumbers. We then define $\tilde k_{99}$ that encloses $99\%$ of the total energy,
\begin{align}\label{eq:k_99}
F_\gamma(\tilde k_{99})=0.99,
\qquad
\tilde k_{99}(\gamma)
=
\frac{L}{\pi\gamma}\sqrt{\ln 100}.
\end{align}
For the bounded domain $\Omega$, we estimate $\tilde{k}_{99}$ numerically using a Hann-tapered fast Fourier transform. The numerical estimates agree closely with the analytical values given by Eq.~\eqref{eq:k_99}.

We use fully connected DNNs with two hidden layers of width $1000$ and $\tanh$ activation functions to fit the log-conductivity fields. This width keeps training close to the linearized gradient-flow regime described by Eq.~\eqref{eq:ntk_solution} while still maintaining computational tractability. We compute the empirical NTK at network initialization and find that its spectrum varies little across ten independent random initializations.

We define the eigenvalue tolerance
\begin{align}
\varepsilon=\epsilon_{\mathrm{mach}}\lambda_1,
\end{align}
where $\lambda_1$ is the largest NTK eigenvalue and $\epsilon_{\mathrm{mach}}$ is the double-precision machine epsilon. The numerical rank $r$ is the number of eigenvalues exceeding $\varepsilon$; here, $r=69$. The eigenvectors associated with the remaining $N-r$ eigenvalues span the numerical null space. For each correlation length, we examine both the fraction of the initial error energy associated with this unresolved subspace and the rate at which the resolved components are learned.

Under the linearized dynamics of Eq.~\eqref{eq:mode_decay}, the initial error amplitude $\alpha_i$ in mode $i$ decays as $\alpha_i e^{-2\lambda_i t}$. Its contribution to the squared error therefore decays as $\alpha_i^2e^{-4\lambda_i t}$. Gradient descent, however, proceeds in discrete steps. Projecting the error update $\mathbf e_{n+1}=(\mathbf I-2\eta\mathbf K)\mathbf e_n$ onto $\mathbf q_i$ shows that one step multiplies $\alpha_i$ by $1-2\eta\lambda_i$. This update is stable for $0<2\eta\lambda_i<2$, while zero-eigenvalue modes remain unchanged. The step count $n$ is related to continuous time by $t=\eta n$, where $\eta$ is the learning rate. The normalized residual MSE after $n$ steps is therefore
\begin{equation}
    R_\gamma(n)
    =
    \frac{\sum_{i=1}^{N}\alpha_i^2(1-2\eta\lambda_i)^{2n}}
    {\sum_{i=1}^{N}\alpha_i^2}.
    \label{eq:residual_mse_discrete}
\end{equation}

Modes with $\lambda_i\leq\varepsilon$ are unresolved at the chosen numerical tolerance. Their contribution determines the long-time plateau
\begin{equation}
R_\gamma(\infty)
=
\frac{\sum_{i=r+1}^{N}\alpha_i^2}
{\sum_{i=1}^{N}\alpha_i^2}.
\label{eq:residual_floor_draw}
\end{equation}
Thus, $R_\gamma(\infty)$ measures the unresolved fraction of the initial squared-error energy. When $\hat{\mathbf y}_0=0$, it can equivalently be interpreted as the fraction of the field energy outside the resolved NTK subspace.

Figure~\ref{fig:train_vs_ntk} plots the normalized training MSE against the rescaled time $\lambda_1t=\lambda_1\eta n$. Thin curves show the measured full-batch gradient-descent histories, while thick, pale curves show predictions from Eq.~\eqref{eq:residual_mse_discrete} for the same field realizations. The error decays rapidly for large $\gamma$ and progressively more slowly as $\gamma$ decreases. For $\gamma=0.02$, it remains close to its initial value throughout the plotted window. At late times, the measured curves depart from the fixed-kernel predictions, most visibly for $\gamma=0.2$, $0.1$, and $0.05$, with the measured errors falling below their predicted values.

\begin{table}[!htbp]
\centering
\caption{Fraction of the field variance left outside the resolved NTK subspace, Eq.~\eqref{eq:residual_floor_draw}, for the five correlation lengths.}
\label{tab:gamma_ntk_diagnostics}
\small
\begin{tabular}{lccccc}
\toprule
$\gamma$ & 0.5 & 0.2 & 0.1 & 0.05 & 0.02 \\
\midrule
$R_\gamma(\infty)$
& $2.35\times10^{-12}$
& $4.84\times10^{-7}$
& $6.37\times10^{-3}$
& $2.25\times10^{-1}$
& $7.54\times10^{-1}$ \\
\bottomrule
\end{tabular}
\end{table}

Table~\ref{tab:gamma_ntk_diagnostics} summarizes $R_\gamma(\infty)$ for the five correlation lengths. At $\gamma=0.5$ and $0.2$, the unresolved fractions are only $2.35\times10^{-12}$ and $4.84\times10^{-7}$, respectively, indicating that essentially all of the field variance lies within the resolved subspace. This fraction increases to $0.64\%$ at $\gamma=0.1$, $22.5\%$ at $\gamma=0.05$, and $75.4\%$ at $\gamma=0.02$. We emphasize that $R_\gamma(\infty)$ is the asymptotic plateau predicted by first-order gradient flow with the kernel held fixed at its initial value. It should not be interpreted as a general bound on the error attainable during real training. The regression sweep in Section~\ref{sec:regression} uses the Adam optimizer with a learning rate schedule, and the associated feature learning can move the kernel away from its initialization. We use the NTK analysis to explain this trend, not to predict the error level reached by the Adam optimizer.


To conclude, as the correlation length decreases, the share of the field energy residing in high-frequency spectrum increases. These high-frequency modes have little overlap with the resolved NTK subspace and consequently initial errors projected on these modes exhibit negligible decay. To address this limitation for small-$\gamma$ fields, we introduce a Fourier feature mapping of the input coordinates later. 

\subsection{PINN Challenge 2: frequency error bias in PDE residuals}\label{sec:frequency_error_bias}

We now turn to the second challenge in modeling subsurface flow with PINNs even when the heterogeneous parameter field itself is represented accurately. The parameter and state variables are coupled via the residual of the governing equation, which enters the PINN loss function as a soft penalty term. We investigate how this penalty affects PINN training as the parameter field becomes increasingly rough. For now, consider the 1D steady-state Darcy equation
\begin{align}
    -\frac{\mathrm d}{\mathrm dx}
    \left(
        K(x)\frac{\mathrm du}{\mathrm dx}
    \right)
    =0,
    \qquad x\in(0,1),
    \label{eq:darcy_1d}
\end{align}
with Dirichlet boundary conditions $u(0)=1$ and $u(1)=0$. We still assume that $y=\ln K$ is a realization of a Gaussian random field with squared-exponential covariance model, and $\gamma\in\{0.5,\,0.1,\,0.02\}$. The exact head solution satisfies
\begin{align}
    u(x)=1-c\int_0^x e^{-y(s)}\,\mathrm ds,
    \qquad
    c=\left(\int_0^1 e^{-y(s)}\,\mathrm ds\right)^{-1}.
    \label{eq:uref_1d}
\end{align}

Expanding Eq.~\eqref{eq:darcy_1d} and dividing both sides by $K$ gives the equivalent $K$-normalized residual
\begin{align}
    \mathcal{R}_L(\hat u):=\hat u''+y'\hat u',
    \qquad  \mathcal{R}_L(u)=0.
    \label{eq:logK_residual}
\end{align}
The head curvature is therefore directly coupled to the log-conductivity gradient. For a stationary squared-exponential $y$ field, the characteristic magnitude of $y'$ scales as $\sigma/\gamma$. Thus, although $u$ remains smoother itself, its curvature can become increasingly large and oscillatory as $\gamma$ decreases.

Assuming that $y$ is known exactly, we ask which frequency components of $u$ are favored by minimizing the physics residual at a finite approximation capacity. To isolate this question from the nonlinear optimization over deep neural network weights, we approximate $u$ in the linear space
\begin{align}
    V_N=\left\{
        \hat u(x)=(1-x)+x(1-x)
        \sum_{j=0}^{N-1}c_jT_j(2x-1)
    \right\},
    \label{eq:VN}
\end{align}
where $T_j$ denotes the Chebyshev polynomial of degree $j$. Every $\hat u\in V_N$ satisfies both Dirichlet conditions, and minimizers below can be computed by linear least squares. The parameter $N$ controls the finest detail representable by $V_N$ and its derivatives, with minimum wavelengths of approximately $\pi/N$ (e.g., about $0.05$ for $N=64$).

\begin{figure}[!htbp]
    \centering
    \begin{subfigure}[t]{0.45\textwidth}
        \centering
        \includegraphics[width=\linewidth]{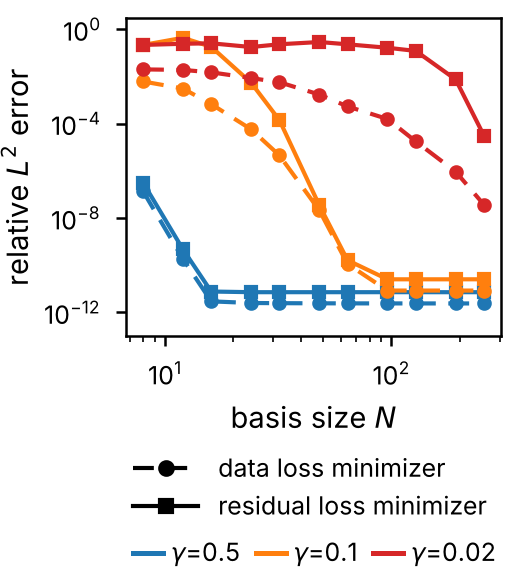}
        \caption{}
        \label{fig:minimizers_error_vs_N}
    \end{subfigure}\hfill
    \begin{subfigure}[t]{0.45\textwidth}
        \centering
        \includegraphics[width=\linewidth]{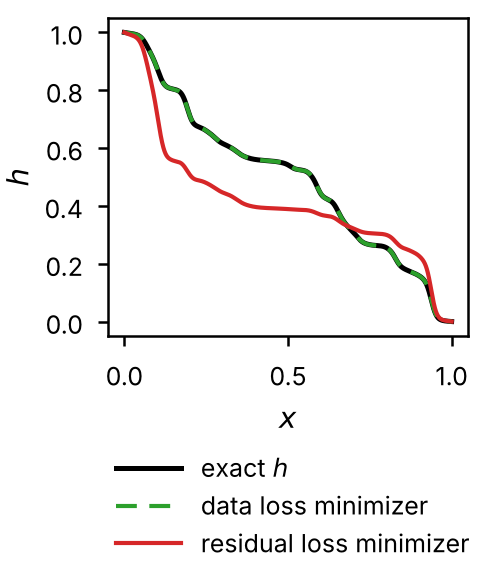}
        \caption{}
        \label{fig:minimizers_head}
    \end{subfigure}

    \medskip
    \begin{subfigure}[t]{0.45\textwidth}
        \centering
        \includegraphics[width=\linewidth]{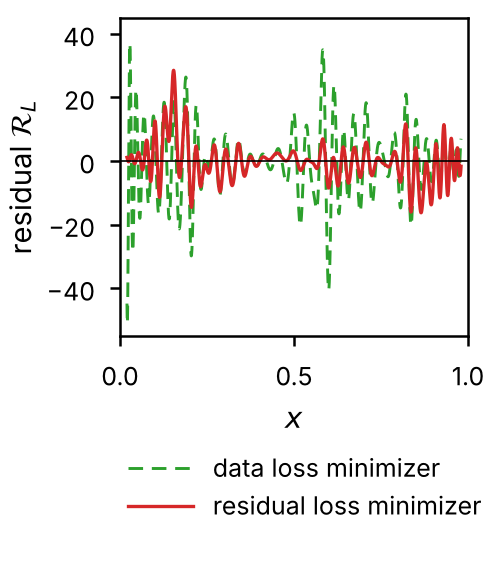}
        \caption{}
        \label{fig:minimizers_residual}
    \end{subfigure}\hfill
    \begin{subfigure}[t]{0.45\textwidth}
        \centering
        \includegraphics[width=\linewidth]{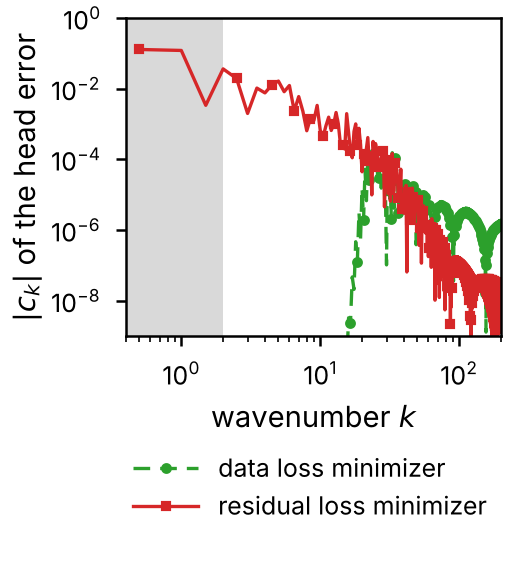}
        \caption{}
        \label{fig:error_spectrum}
    \end{subfigure}
    \caption{Data-loss and residual-loss minimizers in the Chebyshev space $V_N$. (a) Relative $L^2$ head error versus basis size $N$ for different $\gamma$. (b) Reference head and the head given by two minimizers for $\gamma=0.02$ and $N=64$. (c) Residuals $\mathcal{R}_L(\hat{u})=\hat u''+y'\hat u'$ of the two minimizers; the residual loss is $123$ for the data-loss minimizer and $37$ for the residual-loss minimizer. (d) Absolute sine coefficients $|c_k|$ of the two head errors versus wavenumber $k$ for $\gamma=0.02$ and $N=64$. The shaded band marks the large-scale components, $k\leq2$.}
    \label{fig:bandlimited_tradeoff}
\end{figure}

We compare the data-loss minimizer
\begin{align}
    u_N^{\mathrm{data}}
    =\operatorname*{arg\,min}_{\hat u\in V_N}
    \int_0^1(\hat u-u)^2\,\mathrm dx,
    \label{eq:data_minimizer}
\end{align}
against the residual-loss minimizer
\begin{align}
    u_N^{\mathrm{res}}
    =\operatorname*{arg\,min}_{\hat u\in V_N}
    \int_0^1 \mathcal{R}_L(\hat u)^2\,\mathrm dx.
    \label{eq:residual_minimizer}
\end{align}
The former gives the best $L^2$ approximation to $u$ in $V_N$, whereas the latter gives the approximation with the smallest normalized PDE residual.

Figure~\ref{fig:minimizers_error_vs_N} shows the relative $L^2$ errors of the two minimizers. For $\gamma=0.5$, both approximate the exact head to about $10^{-11}$ once $N\geq16$. For $\gamma=0.1$, the corresponding error plateau is reached only around $N=64$. This indicates that, with sufficient resolution, residual minimization can closely recover the head obtained by the data minimizer. The situation differs for $\gamma=0.02$, where the two minimizers remain distinct over the entire range of $N$ considered. At $N=64$, $u_N^{\mathrm{data}}$ achieves a relative $L^2$ head error of only $5.3\times10^{-4}$, whereas substituting this head prediction into the residual loss yields a value of $123$, because unresolved small-scale head curvature remains in the residual (Fig.~\ref{fig:minimizers_residual}). The residual-loss minimizer $u_N^{\mathrm{res}}$ reduces the residual loss to around $37$, yet its relative $L^2$ head error increases to $0.23$, producing a visible departure from the reference head (Fig.~\ref{fig:minimizers_head}). Thus, when approximation capacity is limited, a smaller PDE residual does not necessarily imply a more accurate solution.

When the approximation space cannot resolve all fine-scale curvature, residual minimization can lower the residual by introducing comparatively large low-frequency head errors. To identify the scales at which the head error lies, we expand the error $e=\hat u-u$ of each minimizer in a sine series,
\begin{align}
    e(x)=\sum_{k}c_k\sin(2\pi kx),
    \qquad k=\tfrac12,1,\tfrac32,\ldots,
    \qquad c_k=2\int_0^1 e(x)\sin(2\pi kx)\,\mathrm dx,
    \label{eq:sine_expansion}
\end{align}
which is possible because $e(0)=e(1)=0$; $k$ is the number of full cycles per unit length. Figure~\ref{fig:error_spectrum} shows $|c_k|$ for $\gamma=0.02$ and $N=64$. We refer to the components with $k\leq2$, whose wavelengths are at least half the domain length, as large-scale errors.  Appendix~\ref{sec:hsf-pinn-appendix} explains this scale dependence with a modal analysis: the second derivative in the strong-form residual weights an error mode approximately in proportion to $k^4$; the HSF loss, which contains only first derivatives, weights it in proportion to $k^2$; and the data misfit weights all modes equally.

The above analysis carries over to the PINN that minimizes the same residual loss over the head-network parameters. Owing to spectral bias, gradient-descent training endows the network with only a finite effective resolution. For small $\gamma$, part of the fine-scale curvature of $u$ therefore remains unresolved, leaving a residual floor. We found the same mechanism in the Hanford Site problem (Section~\ref{sec:hanford}): a head network fitted to the reference head achieves an error of $0.03$~m yet retains a residual of $380$. Training on the strong-form PINN residual loss instead reduces the residual to $90$, while the head error grows to $2.8$~m.

\section{Methodology}

\subsection{Multi-scale DNN with Learnable Fourier Feature Embeddings}\label{sec:multiscale}

In this work, we lift the raw physical coordinates into a higher-dimensional Fourier feature embedding, thereby mitigating the spectral bias of the network. Beyond fixed Fourier features, we consider learnable embeddings whose rendered frequency content is optimized jointly with the network parameters, which reduces the dependence on a manually selected frequency hyperparameter. We further introduce a multi-scale extension in which multiple Fourier feature embeddings are distributed across parallel subbranches.

The standard Fourier feature embedding maps $\mathbf{x}\in\mathbb{R}^d$ to $\boldsymbol\zeta(\mathbf{x})\in\mathbb{R}^{2m}$:
\begin{align}
\boldsymbol\zeta(\mathbf{x}) =
\frac{1}{\sqrt{2m}}
\begin{bmatrix}
\cos\left(2\pi \mathbf{B}\mathbf{x}\right) \\
\sin\left(2\pi \mathbf{B}\mathbf{x}\right)
\end{bmatrix},
\label{eq:fourier_mapping}
\end{align}
where the trigonometric functions $\cos(\cdot)$ and $\sin(\cdot)$ act component-wise. Here, $\mathbf{x}$ denotes the coordinates rescaled to $[-1,1]^d$, so that an entry $b_i$ of $\mathbf{B}$ corresponds to $2b_i$ cycles across the domain in coordinate direction $i$. The entries of $\mathbf{B}\in\mathbb{R}^{m\times d}$ are sampled independently from $\mathcal{N}(0,\sigma_{F}^2)$ and held fixed during training. The variance $\sigma_{F}^2$ controls the embedding bandwidth and hence the range of spatial frequencies that the network can readily learn. Larger $\sigma_{F}$ values generally improve the representation of fine-scale variations, but excessively large values produce high-frequency artifacts and poor interpolation between training points \cite{tancik2020fourier}. A standard feed-forward DNN then produces the prediction from the embedded coordinates:
\begin{align}
f_{\boldsymbol{\theta}}(\mathbf{x})
=
\mathcal{NN}\left(\boldsymbol\zeta(\mathbf{x});\boldsymbol{\theta}\right).
\label{eq:ff_dnn}
\end{align}

When the target frequency content is unknown a priori, selecting $\sigma_{F}$ is problem-dependent and may require extensive tuning. This is the case in forward problems, because the spectrum of the solution, for example the head, is not known before the problem is solved. This limitation is even more acute in inverse problems, where sparse observations leave the parameter field's frequency content largely unknown. We therefore treat $\mathbf{B}$ as a trainable matrix $\mathbf{B}_{\theta}$ that can be optimized jointly with the network weights, and pass the embedding through a shallow nonlinear feature-mixing map before the main network:
\begin{align}
f_{\boldsymbol{\theta}}(\mathbf{x})
=
\mathcal{NN}
\left(
\mathbf{W}_2\,
\mathrm{GELU}
\left(
\mathbf{W}_1\boldsymbol\zeta_{\boldsymbol{\theta}}(\mathbf{x})+\mathbf{b}_1
\right)
+\mathbf{b}_2;\ \boldsymbol{\theta}
\right).
\label{eq:lff_dnn}
\end{align}
Here, $\mathrm{GELU}$ is the Gaussian error linear unit, $\boldsymbol\zeta_{\boldsymbol{\theta}}$ is the embedding~\eqref{eq:fourier_mapping} constructed from $\mathbf{B}_{\theta}$, and $\mathbf{W}_1, \mathbf{W}_2, \mathbf{b}_1$, and $\mathbf{b}_2$ are also trainable. This construction improves flexibility in two ways. The trainable $\mathbf{B}_{\theta}$ can relocate frequencies toward the target's dominant scales instead of relying on a prescribed bandwidth, while the feature-mixing map, which follows \citeA{li2021learnablefourier}, enables amplitude modulation and nonlinear interactions among Fourier modes. 

\begin{figure}[htbp]
    \centering
    \includegraphics[width=0.99\textwidth]{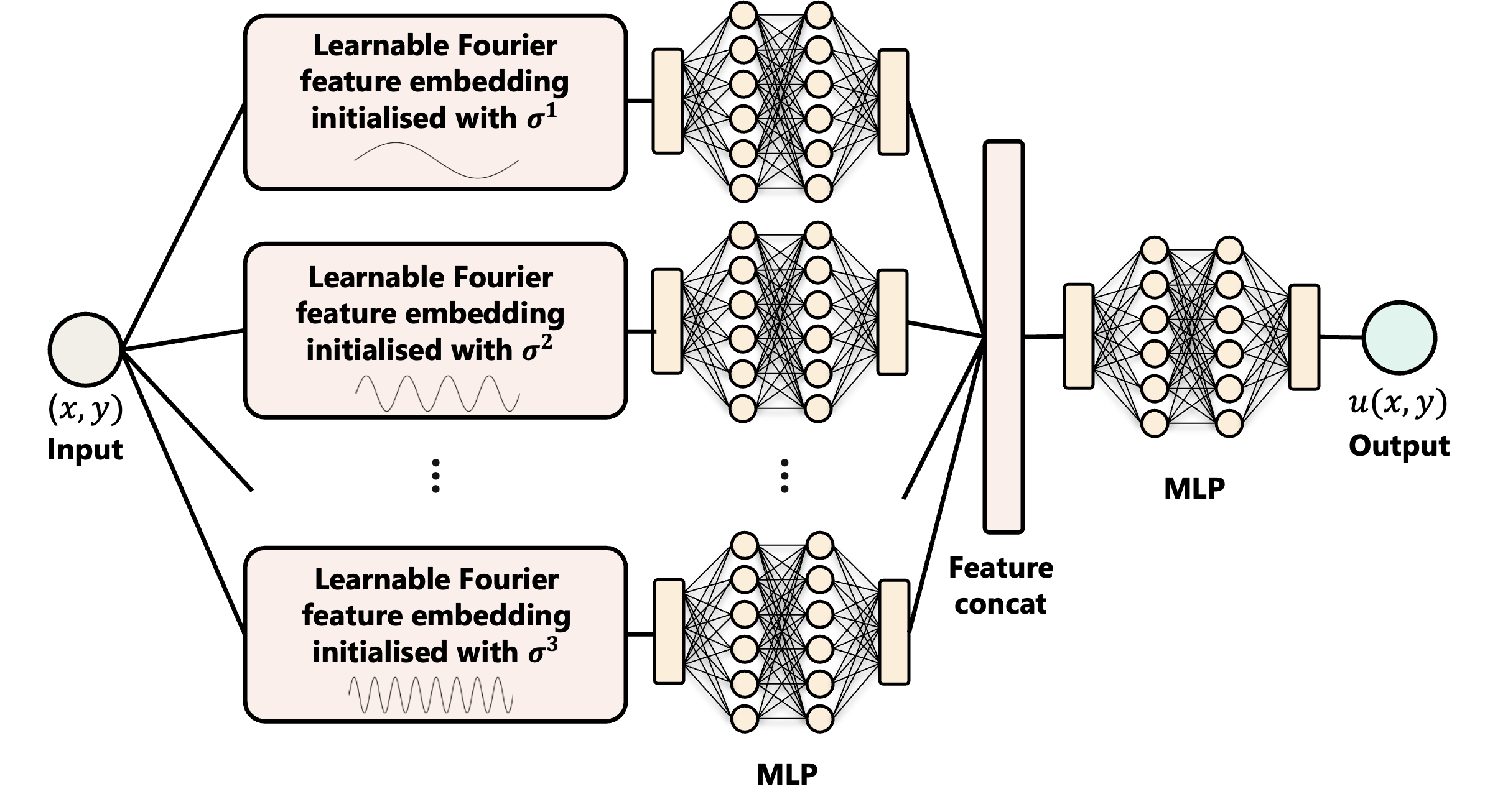}
    \caption{Schematic of the multi-scale learnable Fourier feature DNN.}
    \label{fig:multiscale_ffdnn}
\end{figure}

We further introduce a parallel multi-scale network architecture because a single bandwidth may be insufficient for problems spanning multiple length scales. The architecture uses $J$ Fourier-feature branches, each initialized with its own scale $\sigma^{j}_{F}$. The embedding for branch $j$ is
\begin{equation}
\boldsymbol\zeta_{j}(\mathbf{x})
=
\frac{1}{\sqrt{2m_{j}}}
\begin{bmatrix}
\cos\left(2\pi \mathbf{B}^{j}_\theta \mathbf{x}\right) \\
\sin\left(2\pi \mathbf{B}^{j}_\theta \mathbf{x}\right)
\end{bmatrix},
\label{eq:parallel_fourier_mapping}
\end{equation}
where the entries of $\mathbf{B}^{j}_\theta\in\mathbb{R}^{m_{j}\times d}$ are initialized from $\mathcal{N}\bigl(0,(\sigma^{j}_{F})^2\bigr)$. The scales $\{\sigma^{j}_{F}\}_{j=1}^{J}$ can be chosen to cover a range of spatial frequencies. For example, a geometric (i.e., logarithmically spaced) sequence allows different branches to specialize in low-, intermediate-, and high-frequency content. Each branch applies a learnable Fourier feature embedding followed by a branch-specific DNN:
\begin{align}
\tilde{\boldsymbol\zeta}_{j}(\mathbf{x})
&=
\mathbf{W}_{2,j}\,
\mathrm{GELU}
\left(
\mathbf{W}_{1,j}\boldsymbol\zeta_{j}(\mathbf{x})+\mathbf{b}_{1,j}
\right)
+\mathbf{b}_{2,j},
\label{eq:parallel_lff_mapping}\\
\mathbf{v}_{j}(\mathbf{x})
&=
\mathcal{NN}_{j}
\left(
\tilde{\boldsymbol\zeta}_{j}(\mathbf{x});\boldsymbol{\theta}_{j}
\right),
\qquad j=1,\ldots,J.
\label{eq:parallel_branch}
\end{align}
The branch outputs, each scaled by a learnable scalar gate $g_j$ initialized to one, are concatenated and passed to a final aggregation network,
\begin{equation}
f_{\boldsymbol{\theta}}(\mathbf{x})
=
\mathcal{H}
\left(
\left[
g_1\mathbf{v}_1(\mathbf{x}),
\ldots,
g_J\mathbf{v}_{J}(\mathbf{x})
\right];
\boldsymbol{\theta}_{\mathcal{H}}
\right),
\label{eq:parallel_lff_dnn}
\end{equation}
where $\mathcal{H}$ is the aggregation network and $[\,\cdot\,]$ denotes feature concatenation.
%

\subsection{Head--stream-function PINN (HSF-PINN)}\label{hsf-pinn}

\begin{figure}[!htb]
    \centering
    \includegraphics[width=\textwidth]{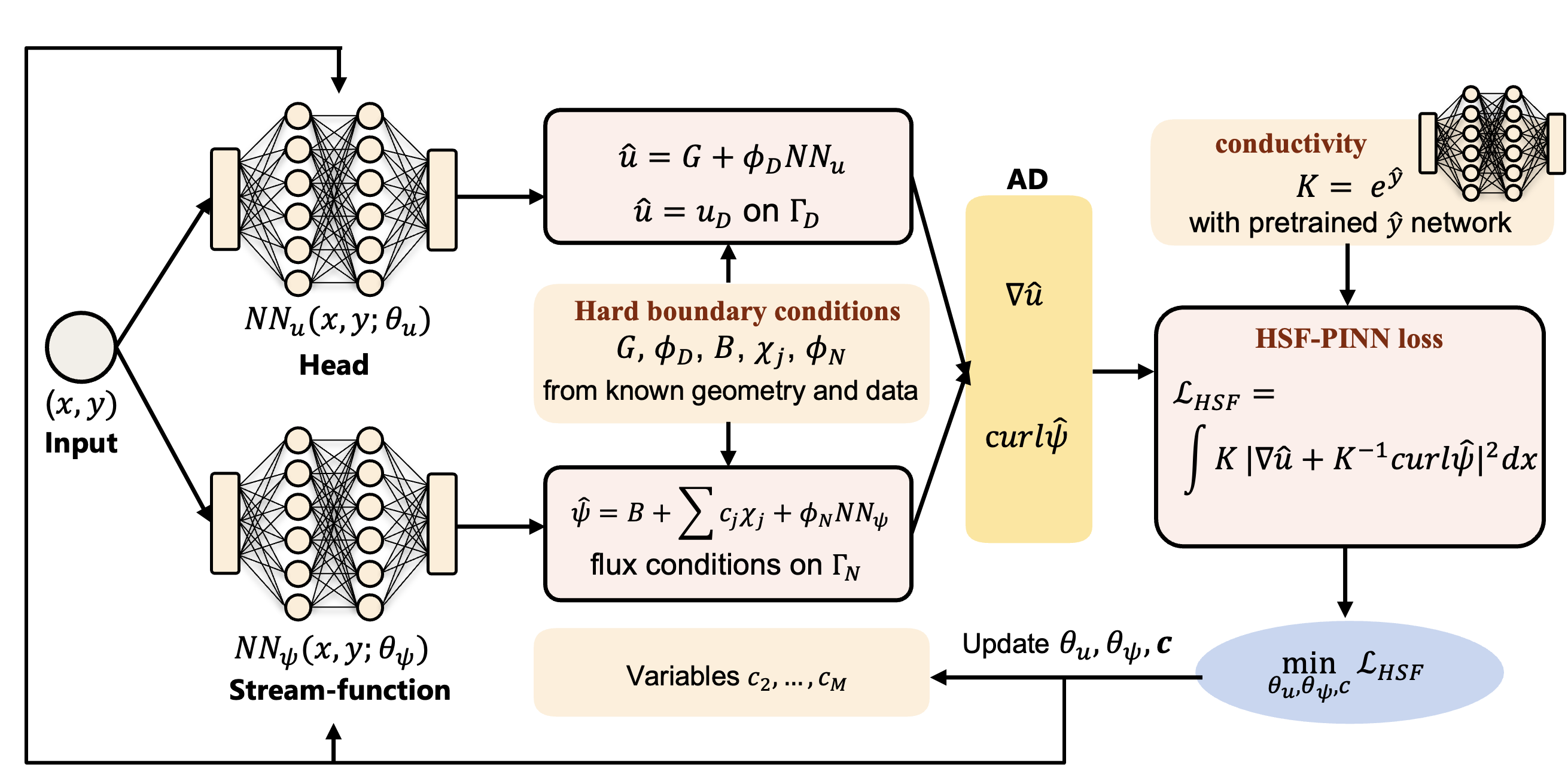}
    \caption{Schematic of the HSF-PINN. Two separate DNNs are combined with fixed boundary functions into the trial functions~\eqref{eq:hsf_u} and~\eqref{eq:hsf_psi}, so that the Dirichlet head, mass conservation, and the flux conditions hold for any network parameters. Automatic differentiation (AD) gives $\nabla\hat u$ and $\operatorname{curl}\hat\psi$, and the loss~\eqref{eq:hsf_loss} penalizes the mismatch between the two fluxes, weighted by the conductivity $K=e^{\hat y}$ from the parameter network. The network parameters and the unknown constants $c_j$ are trained jointly.}
    \label{fig:hsf_schematic}
\end{figure}

Section~\ref{sec:frequency_error_bias} showed that the strong-form residual loss with second derivatives of hydraulic head can lead to frequency error bias in the learning process, and this frequency error bias grows with the roughness of parameter $y$. Once the unresolved fine-scale residual dominates the loss, the optimizer struggles to reduce coarse-scale head errors. In this section, we introduce a PINN formulation that measures the head error in a first-order norm, reducing its sensitivity to the roughness of $y$ and fine-scale head errors. The formulation employs two networks to represent the hydraulic head and stream function, respectively, and is therefore termed the head--stream function PINN. Figure~\ref{fig:hsf_schematic} shows the schematic for the HSF-PINN method.

\subsubsection{stream functions}
In two dimensions, mass conservation $\nabla\cdot\mathbf{q}=0$ allows the Darcy flux to be represented as the curl of a stream function $\psi$:
\begin{align}
  \mathbf{q}=\operatorname{curl}\psi
  \coloneqq\left(\frac{\partial\psi}{\partial x_2},
  \,-\frac{\partial\psi}{\partial x_1}\right),
  \qquad
  \mathbf{q}\cdot\mathbf{n}=\frac{\partial\psi}{\partial s},
  \label{eq:stream_function}
\end{align}
where $s$ is the arc length along $\partial\Omega$, oriented so that $\Omega$ lies on the left. 

The difference of the stream function evaluated at two points, $\psi(\mathbf{x}_B)-\psi(\mathbf{x}_A)$, is the discharge across any curve connecting $\mathbf{x}_A$ to $\mathbf{x}_B$. The boundary relation in Eq.~\eqref{eq:stream_function} therefore converts prescribed flux conditions on $\Gamma_N$ into conditions on the boundary values of $\psi$. To see this, let $\Gamma_N^1,\dots,\Gamma_N^M$ denote components of $\Gamma_N$, and suppose that $\mathbf{q}\cdot\mathbf{n}=-q_N^j$ on $\Gamma_N^j$. Integrating the boundary relation along each component gives
\begin{align}
  \psi(s)=c_j-\int_{s_j}^{s}q_N^j\,\mathrm{d}s',
  \qquad s\in\Gamma_N^j,\quad j=1,\dots,M,
  \label{eq:psi_bc}
\end{align}
where $s_j$ is a fixed starting point on $\Gamma_N^j$ and $c_j=\psi(s_j)$. The prescribed inflow therefore determines how $\psi$ varies along each boundary component, up to the constant $c_j$. In particular, $\psi$ is constant along a no-flow wall. Since adding a constant to $\psi$ does not change $\mathbf{q}$, we fix one global additive constant by setting $c_1=0$. The remaining $M-1$ constants are unknown and are learned together with the network parameters.

In Case~2 of Section~\ref{sec:2d_darcy_rect}, the top and bottom no-flow walls give $\psi=c_1 = 0$ and $\psi=c_2$, where $c_2$ is the total discharge between the two Dirichlet boundaries. In Case~3 (Section~\ref{sec:hanford}), the Neumann part of the outer domain boundary and the walls of the five voids give five unknown constants, which set how much of the flow passes on each side of each void. 

\subsubsection{handling of boundary conditions}
In the HSF-PINN framework, both Dirichlet and Neumann boundary conditions are imposed exactly through the following constructions. Fixed functions carry the known boundary data, trainable constants represent unknown boundary offsets, and neural-network terms multiplied by boundary-vanishing functions provide the remaining flexibility:
\begin{align}
  \hat u(\mathbf{x};\boldsymbol\theta_u)
  &=G(\mathbf{x})+\phi_D(\mathbf{x})\,
  \mathcal{NN}_u(\mathbf{x};\boldsymbol\theta_u),
  \label{eq:hsf_u}\\
  \hat\psi(\mathbf{x};\boldsymbol\theta_\psi,\mathbf{c})
  &=B(\mathbf{x})+\sum_{j=2}^{M} c_j\,\chi_j(\mathbf{x})
  +\phi_N(\mathbf{x})\,
  \mathcal{NN}_\psi(\mathbf{x};\boldsymbol\theta_\psi).
  \label{eq:hsf_psi}
\end{align}
With these constructions, $\hat u$ satisfies the Dirichlet conditions and $\operatorname{curl}\hat\psi$ satisfies flux conditions for any values of the network parameters. Therefore, only Darcy's law, $\mathbf q=-K\nabla u$, remains to be enforced in the loss.

The individual terms have the following roles:
\begin{itemize}
  \item $G$ is a fixed function that carries the prescribed Dirichlet boundary values. It need not approximate the head in the interior of the domain.
 \item $\phi_D$ is a boundary-vanishing weight that switches off the network approximation on $\Gamma_D$ while leaving it active elsewhere. It must satisfy three conditions: (i) $\phi_D=0$ on $\Gamma_D$; (ii) $\phi_D\neq0$ in $\Omega$ and on $\Gamma_N$; and (iii) $\partial\phi_D/\partial n\neq0$ on $\Gamma_D$, where $\partial/\partial n$ denotes the derivative along the normal to $\Gamma_D$. Condition~(i) ensures that $\hat u= G$ on $\Gamma_D$ for any $\boldsymbol\theta_u$, while condition~(ii) leaves $\hat u$ free elsewhere. Condition~(iii) is needed because the flux through the Dirichlet boundary is unknown and must remain part of the solution. To see this, differentiating Eq.~\eqref{eq:hsf_u} gives
  \begin{align}
    \frac{\partial\hat u}{\partial n}
    =\frac{\partial G}{\partial n}
    +\frac{\partial\phi_D}{\partial n}\,\mathcal{NN}_u
    \qquad\text{on }\Gamma_D. \nonumber
  \end{align}
  Thus, when $\partial\phi_D/\partial n\neq0$, the network term can adjust the normal derivative and hence the boundary flux at $\Gamma_D$. For example, choosing $\phi_D=d_D^2$, where $d_D$ is the distance to $\Gamma_D$, would give $\partial\phi_D/\partial n=0$ on $\Gamma_D$. This leads to $\partial\hat u/\partial n=\partial G/\partial n$ on $\Gamma_D$, imposing a spurious flux condition.
  
  \item $B$ plays the same role as $G$ for the stream function. On each $\Gamma_N^j$, $B(s)=-\int_{s_j}^{s}q_N^j\,\mathrm{d}s'$, that is, minus the cumulative inflow measured from the starting point $s_j$. The unknown constants $c_j$ in Eq.~\eqref{eq:psi_bc} are not part of $B$; they are carried by the next term.

  \item $\chi_j$ carries the unknown constant $c_j$ onto the $j$th Neumann component. $\chi_j$ equals one on $\Gamma_N^j$ and zero on the other components of $\Gamma_N$. Thus, $B+\sum_j c_j\chi_j$ reproduces Eq.~\eqref{eq:psi_bc} for any values of the constants. Because $c_1=0$ fixes the additive constant of $\psi$, the sum in Eq.~\eqref{eq:hsf_psi} runs over $j=2,\dots,M$.
    
  \item $\phi_N$ is similar to $\phi_D$: it switches off the network prediction of the stream function on $\Gamma_N$ and leaves it active everywhere else. $\phi_N$ vanishes on $\Gamma_N$ and is nonzero in $\Omega$ and on $\Gamma_D$, leaving $\hat\psi$ free on the Dirichlet boundary. 
\end{itemize}

On simple domains, these functions can be written explicitly. On irregular domains, we construct $G$, $B$, and $\chi_j$ by inverse-distance interpolation over the boundary segments \cite{rvachev2001transfinite, sukumar2022exact}, and $\phi_D$ and $\phi_N$ as saturating functions of the distance to $\Gamma_D$ and $\Gamma_N$, respectively. These constructions require only the boundary geometry and boundary data, with no mesh and no auxiliary problem to solve, and their gradients are available in closed form at every collocation point. The interpolated functions $G$, $B$, and $\chi_j$ are continuously differentiable in $\Omega$. The functions $\phi_D$ and $\phi_N$ are Lipschitz continuous. The specific forms of $G$, $B$, $\chi_j$, $\phi_D$, and $\phi_N$ for Cases~2 and~3 are given in Sections~\ref{sec:2d_darcy_rect} and~\ref{sec:hanford}, respectively. We note that the particular choices of them only affect training convenience rather than the functions that can be represented. Indeed, two lifts with the same boundary values differ by a function that vanishes on the boundary, and this difference can be absorbed into the neural network term.

\subsubsection{loss function}
After imposing the boundary conditions, only Darcy's law remains to be enforced. The head and stream function represent the flux as $-K\nabla\hat u$ and $\operatorname{curl}\hat\psi$, respectively. We require the two to agree by minimizing their weighted squared difference:
\begin{align}
  \mathcal{L}_{\mathrm{HSF}}
  &=\int_\Omega K\,\Bigl|\nabla\hat u+K^{-1}\operatorname{curl}\hat\psi\Bigr|^2\,\mathrm{d}\mathbf{x}
  \nonumber\\
  &\approx\frac{|\Omega|}{N_r}\sum_{i=1}^{N_r}
  K(\mathbf{x}_r^{(i)})\,\Bigl|\nabla\hat u(\mathbf{x}_r^{(i)})
  +K^{-1}(\mathbf{x}_r^{(i)})\operatorname{curl}\hat\psi(\mathbf{x}_r^{(i)})\Bigr|^2.
  \label{eq:hsf_loss}
\end{align}
Writing $\hat{\mathbf q}=-K\nabla\hat u$, the integrand becomes $K^{-1}|\hat{\mathbf q}-\operatorname{curl}\hat\psi|^2$. It can therefore be interpreted as the dissipation associated with the mismatch between the Darcy flux implied by the head and the mass-conserving flux represented by the stream function. Unlike the second-order strong-form residual, this loss requires only first derivatives of the head networks. Moreover, $y$ enters only through the values of $K$, without requiring $\nabla y$. Since all boundary conditions are built into the trial functions, the loss contains no boundary terms or boundary weights to tune. Further discussion of the HSF-PINN loss is given in \ref{sec:hsf-pinn-appendix}.


\section{Numerical Results}

\subsection{Error Metrics}
In this study, we use the relative $\ell^2$ error and the $\ell^\infty$ error to quantify the accuracy of the predicted solutions against the reference solutions. The relative $\ell^2$ error between a given function $h$ and its prediction $\hat{h}$ is defined as
\begin{align}\label{eq:lp_error}
    \varepsilon_{r\ell2}
    &=
    \left[
    \frac{\sum_{i=1}^{N} \left( \hat{h}(\mathbf{x}_i) - h(\mathbf{x}_i) \right)^2}
    {\sum_{i=1}^{N} h^2(\mathbf{x}_i)}
    \right]^{\frac{1}{2}},
\end{align}
where $N$ is the number of evaluation points. This metric measures the global discrepancy between the predicted and reference fields.

To quantify the largest local discrepancy, we compute the $\ell^\infty$ error, defined as the maximum absolute pointwise error:
\begin{align}
    \varepsilon_{\infty}
    &=
    \max_{1 \leq i \leq N}
    \left| \hat{h}(\mathbf{x}_i) - h(\mathbf{x}_i) \right|.
    \label{eq:linf_error}
\end{align}
For Case~3, we also report the root-mean-square error
\begin{align}
	\mathrm{RMSE}= \left[ \frac{1}{N}\sum_{i=1}^{N}(\hat h(\mathbf x_i)-h(\mathbf x_i))^2 \right]^{1/2}
	\label{eq:rmse}
\end{align}


\subsection{Case 1: 2D parameter field learning with varying correlation lengths}\label{sec:regression}

\begin{figure}[!htbp]
    \centering
    \includegraphics[width=0.94\linewidth]{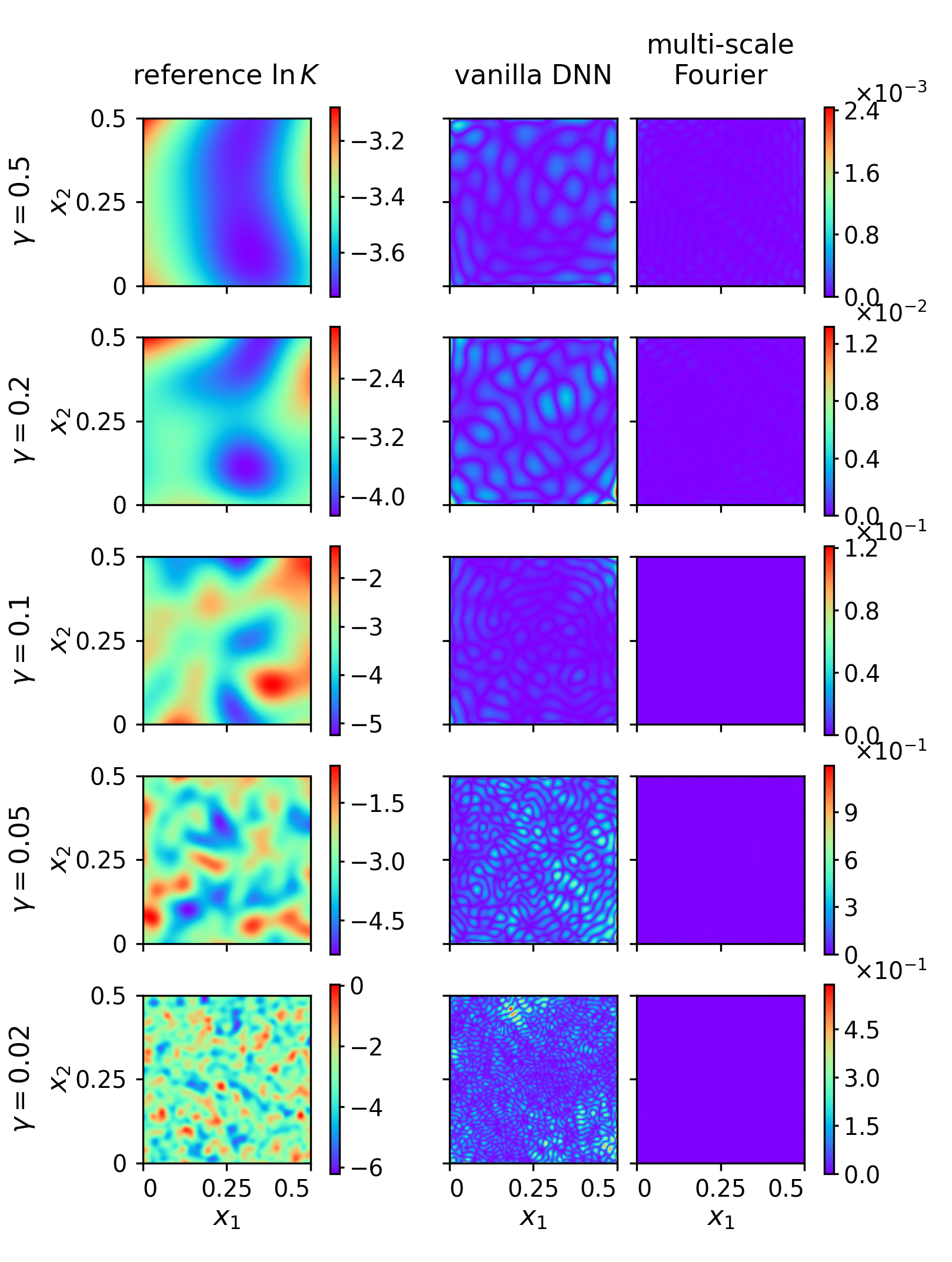}
    \caption{Case 1 results. Reference $\ln K$ fields (left) and absolute prediction errors for the standard DNN (middle) and the multi-scale Fourier network with learnable frequencies (right) at five correlation lengths. Rows correspond to $\gamma=0.5,0.2,0.1,0.05$, and $0.02$, from top to bottom. Each error map shows the best result among ten initialization seeds for the corresponding architecture and $\gamma$.}
    \label{fig:regression_gamma_fields}
\end{figure}

In this experiment, we train and compare different DNN backbones to approximate the log-conductivity field $y$ using the Adam optimizer. The reference fields $y_{\mathrm{ref}}$ are the same realizations of a Gaussian process with $\gamma=0.5,0.2,0.1,0.05$, and $0.02$, matching the spectral-bias experiments in Section~\ref{sec:ntk_numerical_example}. The reference $y$ fields are shown in the leftmost column of Fig.~\ref{fig:regression_gamma_fields}.


Three DNN backbones are compared: (i) a standard fully connected neural network with three $\tanh$ hidden layers and $333$ neurons per layer; (ii) a multi-scale learnable Fourier feature DNN with three parallel branches, $64$ frequencies ($128$ Fourier features) per branch, branch trunks of size $128$--$128$--$64$ with $\tanh$ activations, and trainable feature matrices $\mathbf{B}^j_\theta$; and (iii) the same multi-scale Fourier feature DNN with $\mathbf{B}^j_\theta$ frozen after initialization, i.e., not trainable.

The standard and the multi-scale learnable Fourier DNNs have comparable numbers of trainable parameters ($223{,}777$ and $223{,}491$, respectively), providing a controlled comparison in terms of model size.

The three Fourier branches are designed to cover low, intermediate, and high wavenumbers. We select their scales $\{\sigma_F^j\}_{j=1}^{3}$ using the measured radial spectrum of $\ln K$ (Fig.~\ref{fig:cumulative_energy}). Since this learning task uses a known reference field, its spectrum is available and can directly guide this selection. Let $k_{50}$ and $k_{99}$ denote the radial wavenumbers below which $50\%$ and $99\%$ of the field energy are contained, respectively.

To relate $\sigma_F^j$ to the wavenumbers represented by branch $j$, note that each row of $\mathbf{B}^j_\theta$ is a two-dimensional Gaussian frequency vector whose entries are drawn independently from $\mathcal{N}(0,\sigma_F^{j,2})$. The magnitude of this vector follows a Rayleigh distribution. For the input scaling used here, its median corresponds to the radial wavenumber
\begin{align}
    k_{\mathrm{med}}^j
    =2\sqrt{2\ln 2}\,\sigma_F^j
    \approx2.35\,\sigma_F^j.
    \label{eq:branch_median_wavenumber}
\end{align}
Thus, $\sigma_F^j$ can be selected directly from a desired typical wavenumber: assigning a branch the median wavenumber $k$ requires $\sigma_F^j\approx k/2.35$.

The finest branch corresponds to the high-wavenumber cutoff $k_{99}$, while for $\gamma\leq0.05$ the coarsest branch corresponds to $k_{50}$:
\begin{equation}
    \sigma_F^3=\frac{k_{99}}{2.35},
    \qquad
    \sigma_F^1=\frac{k_{50}}{2.35},
\end{equation}
where $k_{50}=3$ for $\gamma=0.05$ and $k_{50}=7$ for $\gamma=0.02$. The middle branch is taken as the geometric mean:
\begin{equation}
    \sigma_F^2=\sqrt{\sigma_F^1\sigma_F^3}.
\end{equation}
For $\gamma\geq0.1$, whose energy is concentrated at the lowest wavenumbers ($k_{50}=1$), we instead fix $\sigma_F^1=0.1$ to maintain coverage of the smooth components; the other two scales are determined in the same way. 
The resulting scales we use are
\begin{align}
(\sigma_F^1,\sigma_F^2,\sigma_F^3)=
\begin{cases}
(0.10,0.29,0.85), & \gamma=0.5,\;0.2  ,\\[2pt]
(0.10,0.41,1.70), & \gamma=0.1,\\[2pt]
(1.27,1.95,2.97), & \gamma=0.05,\\[2pt]
(2.97,4.63,7.22), & \gamma=0.02.
\end{cases} \nonumber
\end{align}

We collect the $y$ values at the $128^2=16{,}384$ grid points and split them into training and test sets using an $80/20$ ratio. The same data split and field realization are used for all DNN architectures and random seeds. Each model is trained with full-batch Adam for $50{,}000$ epochs, with the learning rate following a cosine decay schedule from $10^{-3}$ to $10^{-5}$. Training is repeated for ten independent initializations.

Figure~\ref{fig:regression_gamma_fields} compares the absolute prediction errors of the standard DNN  and the multi-scale Fourier network with learnable frequencies at five correlation lengths. Table~\ref{tab:gamma_regression} shows that the standard DNN degrades sharply as $\gamma$ decreases: its test $r\ell_2$ error increases from $4.35\times10^{-5}$ at $\gamma=0.5$ to $2.09\times10^{-2}$ at $\gamma=0.02$, a factor of approximately $480$. The corresponding increase is from $1.14\times10^{-5}$ to $6.34\times10^{-4}$ (approximately $56\times$) for the multi-scale learnable Fourier network and from $1.98\times10^{-5}$ to $7.93\times10^{-4}$ (approximately $40\times$) for the frozen variant. The learnable Fourier network outperforms the standard DNN by factors of $3.8$ at $\gamma=0.5$ and $33$ at $\gamma=0.02$, and achieves the lowest mean $r\ell_2$ error at every $\gamma$.

\begin{table}[t]
\centering
\caption{Relative $\ell^2$ and maximum absolute pointwise errors for the test data in Case 1 with three different DNN backbones. Each entry is the mean over ten DNN independent initializations. }
\label{tab:gamma_regression}
\begin{adjustbox}{max width=\textwidth}
\begin{tabular}{lcccccc}
\toprule
$\gamma$ & \multicolumn{2}{c}{Standard DNN}
         & \multicolumn{2}{c}{Multi-scale Fourier ($\mathbf{B}^j_\theta$ learnable)}
         & \multicolumn{2}{c}{Multi-scale Fourier ($\mathbf{B}^j_\theta$ frozen)} \\
\cmidrule(lr){2-3}\cmidrule(lr){4-5}\cmidrule(lr){6-7}
 & $\varepsilon_{r\ell2}$ & $\varepsilon_{\infty}$ & $\varepsilon_{r\ell2}$ & $\varepsilon_{\infty}$ & $\varepsilon_{r\ell2}$ & $\varepsilon_{\infty}$ \\
\midrule
0.5  & $4.35\times10^{-5}$ & $9.19\times10^{-4}$
     & $\mathbf{1.14\times10^{-5}}$ & $3.17\times10^{-4}$
     & $1.98\times10^{-5}$ & $4.85\times10^{-4}$ \\
0.2  & $3.21\times10^{-4}$ & $8.87\times10^{-3}$
     & $\mathbf{3.58\times10^{-5}}$ & $8.38\times10^{-4}$
     & $6.43\times10^{-5}$ & $1.47\times10^{-3}$ \\
0.1  & $1.51\times10^{-3}$ & $5.83\times10^{-2}$
     & $\mathbf{5.89\times10^{-5}}$ & $1.23\times10^{-3}$
     & $1.41\times10^{-4}$ & $3.59\times10^{-3}$ \\
0.05 & $3.90\times10^{-3}$ & $8.84\times10^{-2}$
     & $\mathbf{1.23\times10^{-4}}$ & $3.27\times10^{-3}$
     & $2.36\times10^{-4}$ & $7.43\times10^{-3}$ \\
0.02 & $2.09\times10^{-2}$ & $3.85\times10^{-1}$
     & $\mathbf{6.34\times10^{-4}}$ & $2.53\times10^{-2}$
     & $7.93\times10^{-4}$ & $2.65\times10^{-2}$ \\
\bottomrule
\end{tabular}
\end{adjustbox}
\end{table}

Freezing $\mathbf{B}^j_\theta$ increases the error by a factor of $1.7$--$2.4$ for $\gamma\geq0.05$, but by only approximately $25\%$ at $\gamma=0.02$, where the difference is within one standard deviation. Learnable Fourier features therefore provide the more robust choice, while random features are adequate only for sufficiently broad target spectra. Here, the scales $\sigma_F^j$ are chosen from the known spectrum of each reference field. For the head and stream-function networks in Cases~2 and~3, whose spectra are unknown, we use the untuned scales $(0.1,1,10)$. The steep growth of the standard-DNN error with decreasing $\gamma$ is a signature of spectral bias, which the multi-scale Fourier basis substantially mitigates.


\subsection{Case 2: 2D synthetic forward Darcy problem}\label{sec:2d_darcy_rect}

\begin{figure}[!htbp]
    \centering
    \includegraphics[width=0.99\linewidth]{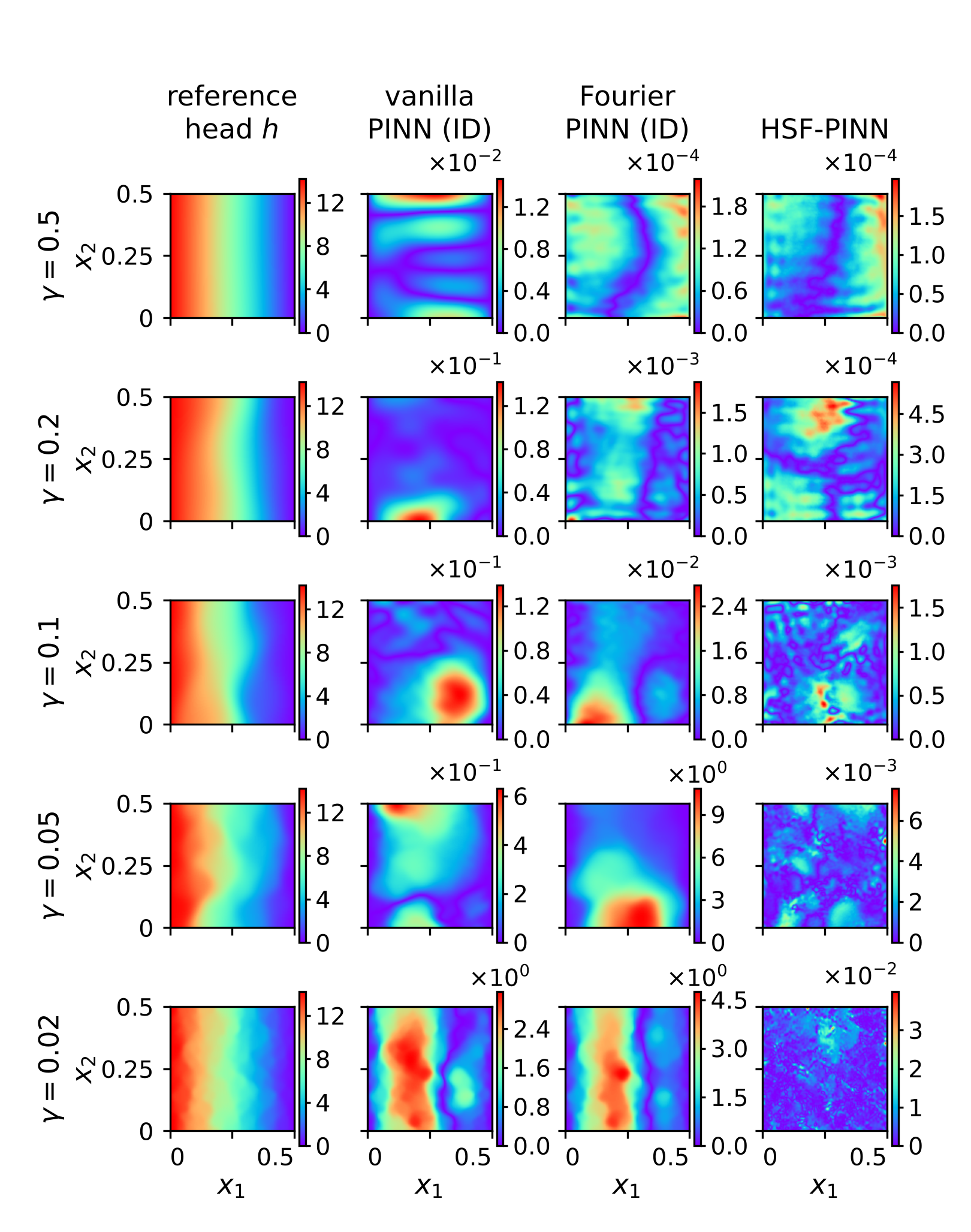}
    \caption{Case 2 results. Reference head (left column) and absolute head errors of the standard PINN, the Fourier PINN, and the HSF-PINN. Rows correspond to $\gamma=0.5,0.2,0.1,0.05$, and $0.02$, from top to bottom. Note that each error map has its own color scale. ID means inverse Dirichlet training. }
    \label{fig:2d_darcy_error}
\end{figure}

We consider the two-dimensional Darcy equation
\begin{align}
    -\nabla\cdot\bigl(K(x_1,x_2)\nabla u(x_1,x_2)\bigr)=0,
    \qquad (x_1,x_2)\in\Omega=[0,L_1]\times[0,L_2],
\end{align}
where $L_1=L_2=0.5$. The boundary conditions are $u=14.19$ at $x_1=0$, $u=0$ at $x_1=L_1$, and no flow at $x_2=0$ and $x_2=L_2$. The log-conductivity fields $y=\ln K$ are the same as those used in previous sections. Reference heads are computed on the same $128\times128$ cell-centered grid using MODFLOW, a control-volume finite-difference simulator \cite{harbaugh2005modflow}. The leftmost column of Fig.~\ref{fig:2d_darcy_error} shows the reference head field corresponding to each correlation length.

In this case, we compare three methods: (i) the standard PINN, a strong-form PINN with Dirichlet lifting in which a plain feed-forward DNN represents the head, (ii) the Fourier PINN, a strong-form PINN with Dirichlet lifting that represents the head using the multi-scale learnable Fourier feature network, and (iii) the HSF-PINN that uses the same Fourier network for the head and stream function, and minimizes the HSF loss~\eqref{eq:hsf_loss}. For each correlation length, all three methods use the same pre-trained $\hat y$ network, which is taken from the multi-scale learnable Fourier feature run in Case~1 with the smallest $r\ell2$ error. The standard PINN uses a feed-forward DNN with three hidden layers of width $200$ and $\tanh$ activations. The Fourier PINN and HSF-PINN use a multi-scale learnable Fourier architecture with $J=3$ branches, $32$ frequencies ($64$ Fourier features) per branch, and branch trunks of size $64$--$64$--$32$. Because the radial spectrum of the head and stream function is not known a priori, the initial branch scales are set to be logarithmically spaced: $(\sigma_F^1,\sigma_F^2,\sigma_F^3)=(0.1,1,10)$. 

All three methods use the Adam optimizer for $50{,}000$ epochs. The base learning rate decays with a exponential schedule from $10^{-3}$ to $10^{-5}$. In PINNs with strong-form loss, the weights of the residual and boundary terms are updated every $100$ epochs using inverse Dirichlet weighting \cite{maddu2022inverse}, with a moving-average factor of $0.9$ and lower and upper bounds of $10^{-6}$ and $10^{6}$, respectively.  At each epoch, $N_r=4096$ collocation points are redrawn with the Latin Hypercube sampling. We found resampling and the Latin Hypercube method both provide Monte Carlo estimate of the residual integral with lower variance than independent uniform sampling. The strong-form PINNs with Dirichlet lifting minimize the PDE residual and no-flow terms of the strong-form loss~\eqref{eq:pinn_loss_forward} and additionally sample $64$ points on each no-flow wall. 

In all three methods, the Dirichlet boundary conditions are imposed exactly through the head ansatz (Dirichlet lifting)
\begin{equation}
    \hat u=(1-\xi)+\xi(1-\xi)\,\mathcal{NN}_u(\mathbf{x};\boldsymbol\theta_u),
    \qquad \xi=x_1/L_1,
\end{equation}
and the HSF-PINN represents the stream function as
\begin{equation}
    \hat\psi=c_2\,\eta+\eta(1-\eta)\,\mathcal{NN}_\psi(\mathbf{x};\boldsymbol\theta_\psi),
    \qquad \eta=x_2/L_2.
\end{equation}
Thus, $\hat\psi=0$ at $x_2=0$ and $\hat\psi=c_2$ at $x_2=L_2$, ensuring that both no-flow conditions hold exactly.

In the notation of Section~\ref{hsf-pinn}, $G=1-\xi$, $\phi_D=\xi(1-\xi)$, $B=0$, and $\phi_N=\eta(1-\eta)$. The bottom wall is $\Gamma_N^1$, with $c_1=0$, while the top wall is $\Gamma_N^2$, with $\chi_2=\eta$ and trainable discharge $c_2$. The discharge uses a separate cosine learning-rate schedule, decaying from $10^{-2}$ to $10^{-4}$. This choice was determined empirically; we found that setting the discharge learning rate one to two orders of magnitude larger than that of the neural network generally works well.

Table~\ref{tab:darcy-compare} reports the relative $\ell^2$ head error $r\ell_2$ and the maximum absolute pointwise head error on the $128\times128$ grid, while Fig.~\ref{fig:2d_darcy_error} shows the corresponding error maps. The HSF-PINN achieves the lowest value of both metrics at every $\gamma$. Although its errors increase as the field becomes rougher, its $r\ell_2$ remains at most $6.16\times10^{-4}$, and its maximum pointwise error remains at most $4.00\times10^{-2}$ across all five cases.

For relatively smooth fields, the Fourier PINN and HSF-PINN achieve comparable relative errors. At $\gamma=0.5$, their errors are $1.03\times10^{-5}$ and $7.96\times10^{-6}$, respectively; at $\gamma=0.2$, they are $5.88\times10^{-5}$ and $2.19\times10^{-5}$. The advantage of the HSF-PINN becomes clearer at $\gamma=0.1$, where its error of $5.04\times10^{-5}$ is approximately $20$ times smaller than that of the Fourier PINN ($9.84\times10^{-4}$). The standard PINN is less accurate throughout these cases, reaching $6.23\times10^{-3}$ at $\gamma=0.1$. Thus, the Fourier backbone improves strong-form training for smooth and intermediate fields.

The contrast is strongest at the two smallest correlation lengths. At $\gamma=0.05$, the HSF-PINN achieves $r\ell_2=1.54\times10^{-4}$ and a maximum error of $7.57\times10^{-3}$. The corresponding values are $2.48\times10^{-2}$ and $6.32\times10^{-1}$ for the standard PINN and $4.91\times10^{-2}$ and $1.08$ for the Fourier PINN. The strong-form relative errors are therefore approximately $160$ and $320$ times the HSF-PINN error, respectively.

At $\gamma=0.02$, the HSF-PINN achieves $r\ell_2=6.16\times10^{-4}$ and a maximum error of $4.00\times10^{-2}$. In comparison, the standard PINN gives $2.04\times10^{-1}$ and $3.16$, while the Fourier PINN gives $2.74\times10^{-1}$ and $4.75$. Their relative errors are approximately $330$ and $440$ times the HSF-PINN error, and their maximum errors are approximately $79$ and $119$ times larger. The HSF-PINN therefore improves both global head accuracy and the largest local error by orders of magnitude.

Because the Fourier PINN and HSF-PINN use the same head-network architecture and initialization, the growing gap cannot be attributed to differences in head-network expressivity or initialization. Instead, it points to the loss formulation as the dominant factor for rough fields. Our results indicate that Fourier features improve head representation, whereas the HSF loss addresses the residual-induced frequency error bias that dominates training for the roughest fields.

\begin{table}[!htbp]
\centering
\caption{Relative $\ell^2$ error and maximum absolute pointwise error of the head
for the 2D Darcy problems. Bold marks the lowest $r\ell_2$ for each $\gamma$. }
\label{tab:darcy-compare}
\begin{adjustbox}{max width=\textwidth}
\setlength{\tabcolsep}{4pt}
\begin{tabular}{lcccccc}
\toprule
$\gamma$ & \multicolumn{2}{c}{standard PINN}
         & \multicolumn{2}{c}{Fourier PINN}
         & \multicolumn{2}{c}{HSF-PINN} \\
\cmidrule(lr){2-3}\cmidrule(lr){4-5}\cmidrule(lr){6-7}
 & $\varepsilon_{r\ell2}$ & $\varepsilon_{\infty}$ & $\varepsilon_{r\ell2}$ & $\varepsilon_{\infty}$ & $\varepsilon_{r\ell2}$ & $\varepsilon_{\infty}$ \\
\midrule
0.5
 & $4.76\times10^{-4}$ & $1.47\times10^{-2}$
 & $1.03\times10^{-5}$ & $2.19\times10^{-4}$
 & $\mathbf{7.96\times10^{-6}}$ & $1.98\times10^{-4}$ \\
0.2
 & $3.23\times10^{-3}$ & $1.42\times10^{-1}$
 & $5.88\times10^{-5}$ & $1.87\times10^{-3}$
 & $\mathbf{2.19\times10^{-5}}$ & $5.67\times10^{-4}$ \\
0.1
 & $6.23\times10^{-3}$ & $1.39\times10^{-1}$
 & $9.84\times10^{-4}$ & $2.78\times10^{-2}$
 & $\mathbf{5.04\times10^{-5}}$ & $1.76\times10^{-3}$ \\
0.05
 & $2.48\times10^{-2}$ & $6.32\times10^{-1}$
 & $4.91\times10^{-2}$ & $1.08\times10^{0}$
 & $\mathbf{1.54\times10^{-4}}$ & $7.57\times10^{-3}$ \\
0.02
 & $2.04\times10^{-1}$ & $3.16\times10^{0}$
 & $2.74\times10^{-1}$ & $4.75\times10^{0}$
 & $\mathbf{6.16\times10^{-4}}$ & $4.00\times10^{-2}$ \\
\bottomrule
\end{tabular}
\end{adjustbox}
\end{table}


As in Section~\ref{sec:frequency_error_bias}, we expand the head error along the flow direction, as $e(x_1,x_2)=\sum_k c_k(x_2)\sin(2\pi k x_1/L_1)$ with wavenumber $k=1/2,1,3/2,\ldots$, take $|c_k|$ as the root-mean-square of $c_k(x_2)$ over $x_2$, and treat $k\le2$, corresponding to wavelengths of at least half the domain, as the large-scale error. The excess error of the strong-form PINNs with Dirichlet lifting is concentrated at the largest scales: at $\gamma=0.02$, their $|c_{1/2}|$ is about $320$ and $440$ times that of the HSF-PINN, whereas the ratio falls to $10$ and $13$ at $k=16$. The HSF formulation alleviates the frequency error bias that is inherent to the strong-form formulation.


\subsection{Case 3: Groundwater flow at the Hanford Site}\label{sec:hanford}

We now consider the two-dimensional steady-state model of groundwater flow at the Hanford Site used by \citeA{yeung2022physics}:
\begin{align}
  \nabla\cdot\left[T(\mathbf{x})\nabla h(\mathbf{x})\right]&=0, & \mathbf{x}\in\Omega, \nonumber\\
  h&=h_D, & \mathbf{x}\in\Gamma_D, \nonumber\\
  T\nabla h\cdot\mathbf{n}&=q_N, & \mathbf{x}\in\Gamma_N,
  \label{eq:hanford}
\end{align}
where $T(\mathbf{x})$ is the depth-averaged transmissivity, $h$ is the hydraulic head, $h_D$ is the prescribed head on the Dirichlet boundary $\Gamma_D$, $q_N$ is the prescribed normal flux on the Neumann boundary $\Gamma_N$, and $\mathbf{n}$ is the outward unit normal.

\begin{figure}[!htb]
    \centering
    \hfill
    \begin{subfigure}[b]{0.49\textwidth}
        \centering
        \includegraphics[width=\textwidth]{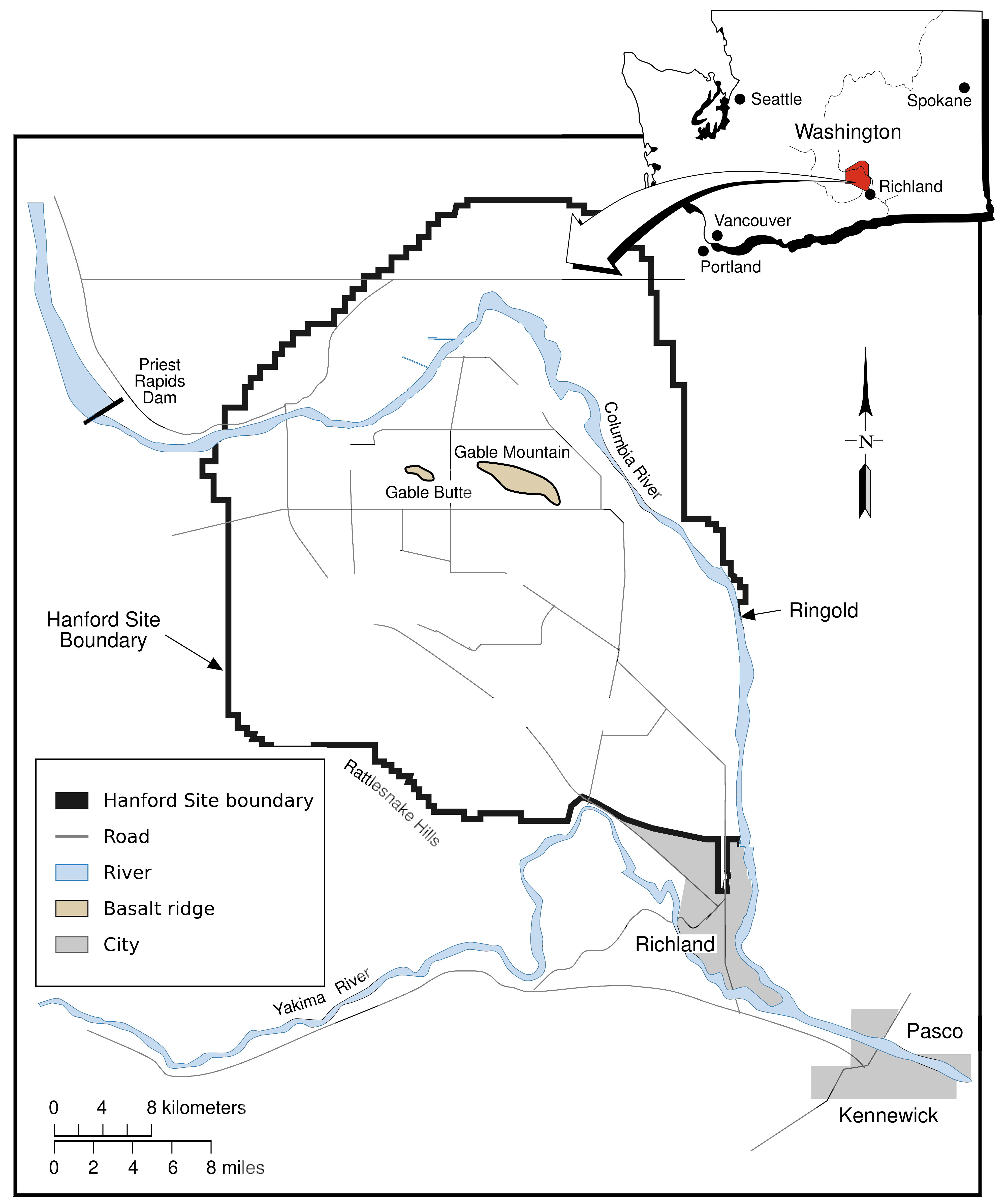}
        \caption{}
        \label{fig:hanford_site_location}
    \end{subfigure}
    \hfill
     \begin{subfigure}[b]{0.49\textwidth}
        \centering
        \includegraphics[width=\textwidth]{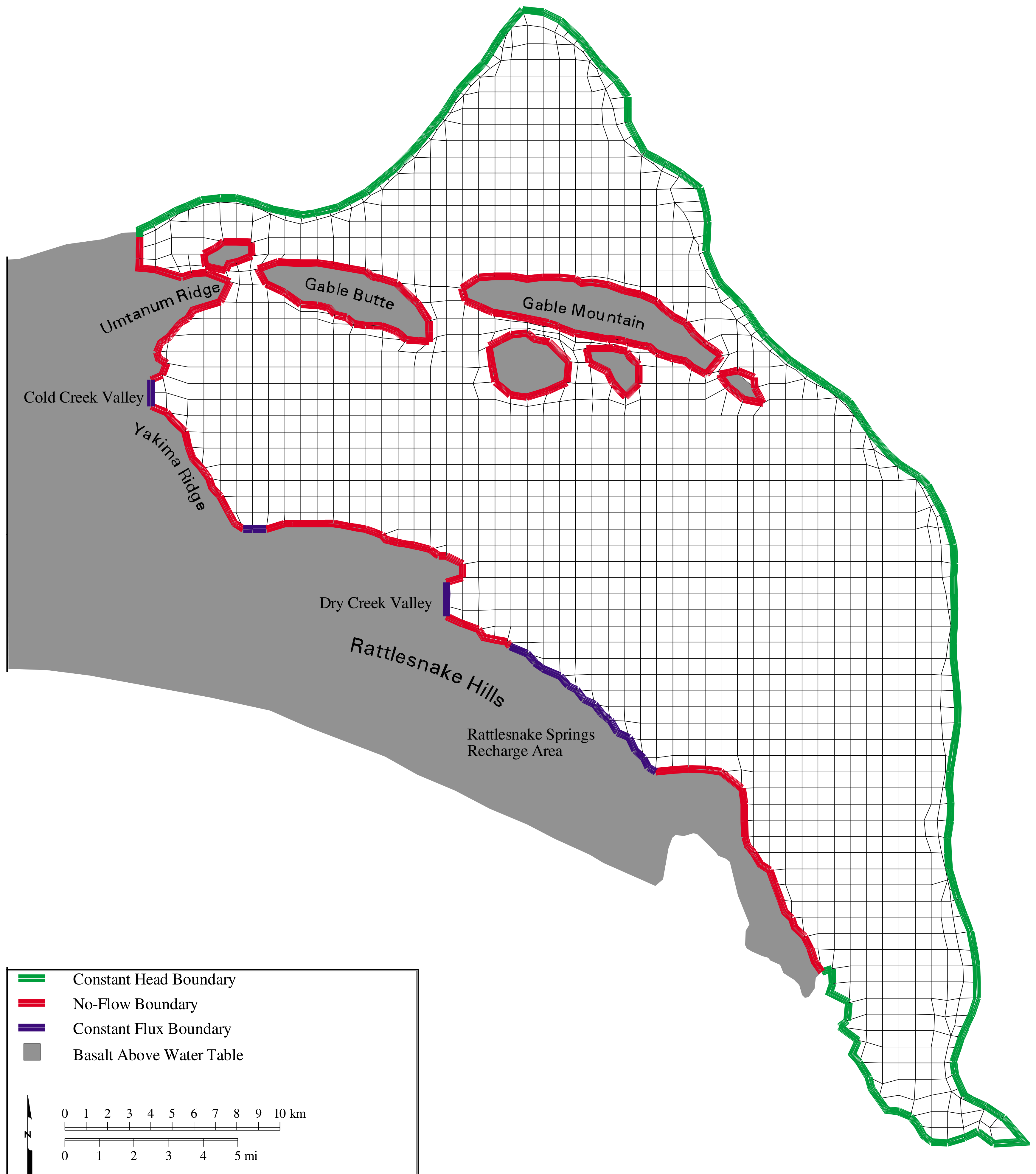}
        \caption{}
        \label{fig:hanford_model_domain}
    \end{subfigure}
    \caption{ (a) Location of the studied Hanford Site in southeastern Washington State of the U.S. The site lies on the Columbia River within the Pasco Basin. The inset  locates the site within Washington State. Figure adapted from \protect\citeA{cole2001hanford}. (b) Domain $\Omega$ of the Hanford Site groundwater model, and the boundary-condition types. }
    \label{fig:hanford_site}
\end{figure}

The studied Hanford Site is a former nuclear production complex on the Columbia River in the U.S. state of Washington and is currently operated by the United States Department of Energy. The site covers approximately $1{,}517$~km$^2$ in the southeastern part of Washington State. The site location and boundary are shown in Fig.~\ref{fig:hanford_site_location}. The site lies within the Pasco Basin of the Columbia Plateau, a structural depression developed in the Columbia River Basalt Group flood basalts and filled with a thick sequence of fluvial, lacustrine, and glaciofluvial sediments. These suprabasalt sediments host the unconfined aquifer. 
The aquifer's saturated thickness exceeds $60$~m locally and pinches out along the flanks of basalt ridges.

The aquifer is strongly heterogeneous. Aquifer tests compiled over five decades and the calibration reported by \citeA{cole2001hanford} indicate transmissivities below $250$~m$^2$/day to above $125{,}000$~m$^2$/day. These large transmissivity contrasts and the complex aquifer geometry make the Hanford Site a stringent real-world test case for evaluating both the multi-scale Fourier representation of the parameter field and the ability of the HSF-PINN to resolve the resulting head fields.

Groundwater flows from recharge areas in the west toward the Columbia River, which forms the regional discharge boundary to the north and east. In model~\eqref{eq:hanford}, the Columbia and Yakima Rivers are represented as prescribed-head boundaries ($h=h_D$ on $\Gamma_D$). Basalt ridges rising above the water table—Umtanum Ridge, Gable Butte, Gable Mountain, Yakima Ridge, and the Rattlesnake Hills—are treated as no-flow boundaries ($q_N=0$). Groundwater underflow entering the domain through the Cold Creek and Dry Creek valleys and from the Rattlesnake Springs recharge area is represented by prescribed fluxes ($q_N\neq0$). These features are shown in Fig.~\ref{fig:hanford_model_domain}.

\begin{figure}[!htbp]
    \centering
    \includegraphics[width=0.98\linewidth]{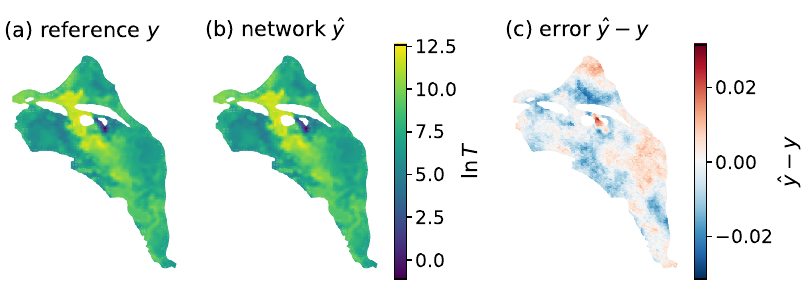}
    \caption{Case~3 log-transmissivity. (a) Reference field $y=\ln T$. (b) Multi-scale learnable Fourier feature network $\hat y$ prediction. (c) Pointwise error $\hat y-y$. All fields are shown at the $23{,}600$ cell centroids; (a) and (b) share one color scale.}
    \label{fig:case3_lnT}
\end{figure}

The transmissivity field and boundary data in Eq.~\eqref{eq:hanford} are derived from the three-dimensional site-wide groundwater model of \citeA{cole2001hanford}. \citeA{yeung2022physics} obtained $T(\mathbf{x})$ by depth-averaging the calibrated three-dimensional conductivity field. $704$ Dirichlet heads between $103.6$ and $120.7$~m are prescribed along the river boundaries $\Gamma_D$; a prescribed inflow enters through $88$ of the $768$ Neumann boundary edges, representing underflow from the Cold Creek and Dry Creek valleys and recharge from the Rattlesnake Springs area; the remaining outer boundary and all void walls are no-flow boundaries \cite{yeung2022physics}. We use the finest ($16\times$) mesh of \citeA{yeung2022physics}, with $23{,}600$ cells, on which the log-transmissivity $y=\ln T$ is obtained by Gaussian-process regression of the cell values of the base mesh. The resulting field ranges from $-1.1$ to $12.6$ (a transmissivity contrast of about $9\times10^5$) (Fig.~\ref{fig:case3_lnT}a).

\begin{figure}[!htbp]
    \centering
    \includegraphics[width=0.98\linewidth]{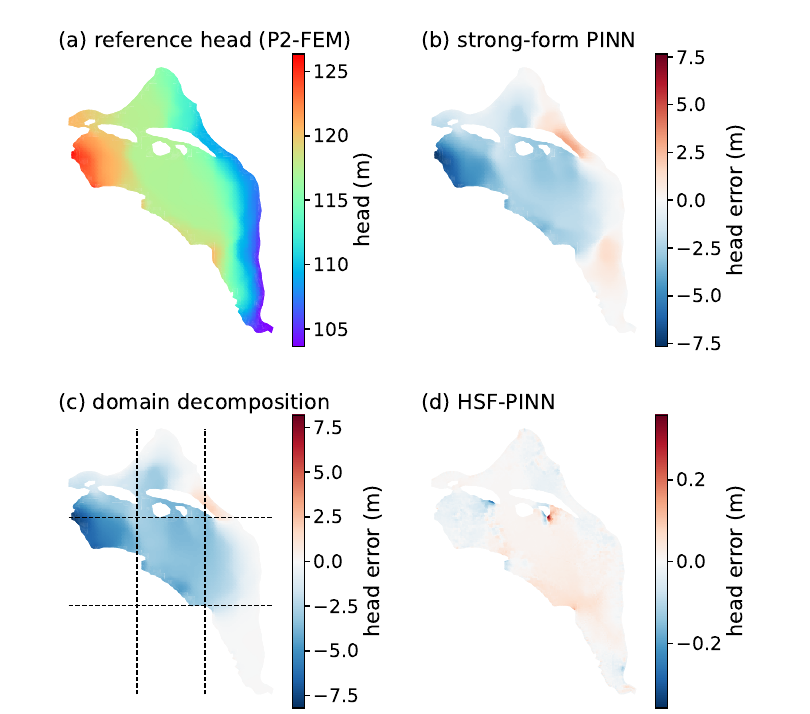}
    \caption{Case~3 head. (a) Finite-element reference head. Pointwise head errors $\hat h-h$ for (b) the strong-form PINN, (c) the strong-form PINN with domain decomposition, and (d) the HSF-PINN; each error panel uses its own color scale. Dashed lines in (c) indicate the $3\times3$ block grid.}
    \label{fig:case3_head}
\end{figure}

The log-transmissivity field $y$ is represented by a multi-scale learnable Fourier feature network $\hat y$ that is pretrained on the field and then frozen; all PINNs below use this same $\hat y$. This $\hat y$ network has $235{,}716$ parameters. It is trained with Adam for $30{,}000$ steps; the learning rate starts at $10^{-3}$ and is multiplied by $0.4$ every $6{,}000$ steps. At the cell centroids, $\hat y$ reaches $\varepsilon_{r\ell2}=9.4\times10^{-4}$ and $\varepsilon_\infty=0.031$ (Fig.~\ref{fig:case3_lnT}). A fully connected $\tanh$ network with three hidden layers of $343$ neurons ($237{,}357$ parameters) reaches $\varepsilon_{r\ell2}=4.5\times10^{-2}$ and $\varepsilon_\infty=2.36$. The reference head is computed with continuous piecewise-quadratic (P2) finite elements on a Delaunay mesh, solving Eq.~\eqref{eq:hanford} with the $\ln T$ field. The reference head ranges from $103.7$ to $126.4$~m (Fig.~\ref{fig:case3_head}a). We report the root-mean-square error (RMSE), $\varepsilon_\infty$, and $\varepsilon_h$ of the predicted head at the $23{,}600$ cell centroids.

We compare four PINNs trained under one common protocol, so that the formulation is the only difference among them.
All four PINNs use the same frozen $\hat y$, the same network architecture, and the same initialization seed. Every network, that is, each head network and the stream-function network of the HSF-PINN, is a multi-scale learnable Fourier feature network (Section~\ref{sec:multiscale}) with $J=3$ branches initialized at $(\sigma_F^1,\sigma_F^2,\sigma_F^3)=(0.1,1,10)$, $64$ frequencies ($128$ Fourier features) per branch, branch networks of size $128$--$128$--$64$ with $\tanh$ activations, and an aggregation network with one hidden layer of $64$ units, giving $235{,}716$ trainable parameters per network. Each PINN is trained with Adam for $50{,}000$ steps. The learning rate decays exponentially from $10^{-3}$ to $10^{-5}$. The global gradient norm is clipped at twice the median of the gradient norms of the previous $100$ steps. At every step, $4096$ new interior collocation points are drawn uniformly from $\Omega$. Wherever a boundary condition enters the loss as a penalty, one new point is drawn uniformly on every boundary edge of the corresponding type at every step ($704$ Dirichlet and $768$ Neumann edges). The Dirichlet data are interpolated linearly along the boundary, as in the reference solution, and the Neumann data are the prescribed inflow per unit edge length. The penalty weights are updated every $100$ steps by inverse Dirichlet weighting, with the same settings as in Case~2.
\begin{itemize}
\item \emph{(i) Strong-form PINN.} A single head network is trained with the loss~\eqref{eq:pinn_loss_forward}, which combines the PDE residual at the interior collocation points with the Dirichlet and Neumann boundary-condition residuals at the boundary points.
\item \emph{(ii) Strong-form PINN with domain decomposition.} The bounding box of $\Omega$ is divided into a $3\times3$ grid of blocks. Blocks covering less than $2\%$ of the area of $\Omega$ are merged with their nearest neighboring block, leaving six subdomains. Each subdomain $\Omega_k$ has its own head network $\hat h_k$ with the same architecture as in (i), giving $1.41\times10^6$ trainable parameters in total. Each point is evaluated using the network of the subdomain containing it. Following the conservative PINN formulation of \citeA{jagtap2020conservative}, the strong-form loss in (i) is augmented with interface terms penalizing jumps in the head and normal flux, i.e., $(\hat h_a-\hat h_b)^2$ and $\left[(\nabla\hat h_a-\nabla\hat h_b)\cdot\mathbf{n}\right]^2$. These terms are evaluated at $512$ points drawn anew on the subdomain interfaces at every optimization step. All other settings are identical to those of the single-network run.
\item \emph{(iii) Strong-form PINN with exact Dirichlet conditions.} The head is represented as $\hat h=G+\phi_D\,\mathcal{NN}_h$, with the same lift $G$ and boundary-vanishing function $\phi_D$ as the HSF-PINN below, so that the Dirichlet conditions hold exactly and only the PDE residual and the Neumann residual remain in the loss. The Laplacian of $\hat h$ uses the closed-form gradients and Laplacians of $G$ and $\phi_D$. This run removes the Dirichlet penalty, and with it the balance between the Dirichlet and residual terms, while keeping the strong-form residual.
\item \emph{(iv) HSF-PINN.} The head and stream function are each represented by a network of the architecture described above. The Dirichlet lift is
\begin{align}
    G(\mathbf{x})
    =\frac{\sum_{s\in\mathcal{E}_D}w_s(\mathbf{x})\,g_s(\mathbf{x})}
    {\sum_{s\in\mathcal{E}_D}w_s(\mathbf{x})},
    \qquad
    w_s(\mathbf{x})=\frac{1}{d_s(\mathbf{x})^2},
    \label{eq:case3_lift}
\end{align}
where $\mathcal{E}_D$ is the set of Dirichlet edges and $d_s(\mathbf{x})$ is the distance from $\mathbf{x}$ to edge $s$. The function $g_s(\mathbf{x})$ is the Dirichlet value at the point on edge $s$ closest to $\mathbf{x}$, interpolated linearly along that edge. As $\mathbf{x}$ approaches an edge, that edge's weight dominates, ensuring that $G=h_D$ on $\Gamma_D$.

The boundary-vanishing function is $\phi_D=\ell\tanh(d_D/\ell)$, where $d_D$ is the distance to $\Gamma_D$ and $\ell=0.1$, approximately one tenth of the domain extent in the model coordinates.  Away from the boundary, $\phi_D$ saturates at $\ell$, which suppresses the effect of kinks in the distance function far from the boundary on $\hat h$.

The Neumann boundary consists of one connected reach of the outer boundary, $\Gamma_N^1$, and the walls of the five voids, $\Gamma_N^2,\dots,\Gamma_N^6$. The stream-function boundary functions use the same interpolation over the set $\mathcal{E}_N$ of $768$ Neumann edges. The lift $B$ interpolates minus the cumulative inflow, Eq.~\eqref{eq:psi_bc}, along $\Gamma_N^1$ and is zero on the void walls. The function
\begin{equation}
    \chi_j
    =\frac{\sum_{s\in\Gamma_N^j}w_s}
    {\sum_{s\in\mathcal{E}_N}w_s}
\end{equation}
interpolates the value one on $\Gamma_N^j$ and zero on all other Neumann edges. In addition, $\phi_N=\ell\tanh(d_N/\ell)$, where $d_N$ is the distance to $\Gamma_N$. The constant on the outer reach is fixed at $c_1=0$, while the five void constants $c_2,\dots,c_6$ are trained together with the networks and determine how the flow divides around each void. All boundary functions and their gradients are evaluated in closed form using double precision. The void constants use a learning rate of $10^{-2}$, ten times that of the network weights, which decays by the same factor per step, from $10^{-2}$ to $10^{-4}$.
\end{itemize}
The implementation, including a script that runs all four PINNs under this protocol, is available in the repository given in the Open Research section.

Table~\ref{tab:case3} lists the errors, and Fig.~\ref{fig:case3_head} shows the corresponding error maps. The strong-form PINN exhibits the large-scale error behavior described in Section~\ref{sec:frequency_error_bias}, with a head RMSE of $2.29$~m and a maximum pointwise error of $7.7$~m. The error is smooth and predominantly basin-scale (Fig.~\ref{fig:case3_head}b). The head is underestimated in $78\%$ of the cells, mostly in the western and central parts of the domain, with a mean signed error of $-1.5$~m over the domain, and overestimated east of the largest void and along part of the eastern boundary. We do not expect longer training alone to remove this error: Section~\ref{sec:frequency_error_bias} shows that minimizers of the strong-form residual in a space of finite resolution carry large-scale head errors, and that strong-form training moves a head network initialized close to the reference away from it. Over the last $5{,}000$ training steps, the RMSE of each strong-form PINN changed by less than $1\%$.

Domain decomposition does not improve accuracy. With six subdomain networks and $1.41\times10^{6}$ parameters, the RMSE increases from $2.29$ to $2.77$~m, and the maximum error increases from $7.7$ to $8.2$~m. The error field retains the same basin-scale structure as that of the single network: the head is underestimated over the western and central parts of the domain, with a mean error of $-2.1$~m. The correlation coefficient between the two error fields is $0.98$ (Fig.~\ref{fig:case3_head}c). This behavior is consistent with Section~\ref{sec:frequency_error_bias}: the weakly constrained large-scale directions arise from the residual operator and the $y$ field rather than the network architecture, so additional local capacity does not remove them here. Each subdomain network minimizes the same strong-form residual, while the interface terms enforce continuity between subdomains without determining the correct basin-scale head. 

Imposing the Dirichlet conditions exactly does not help either. The exact-Dirichlet PINN has a head RMSE of $2.74$~m and a maximum error of $6.35$~m, similar to the strong-form PINN with penalized boundary conditions. This run has no Dirichlet penalty and therefore no balance between the Dirichlet and residual terms to tune, so the large-scale error cannot be attributed to the boundary weighting. It is consistent with Section~\ref{sec:frequency_error_bias}, where the boundary conditions also hold exactly and the residual minimizer still carries a large-scale error. Its flux error is the largest of the four runs (Table~\ref{tab:case3}).

\begin{table}[!htbp]
\centering
\caption{Case 3: errors of the predicted head and Darcy flux against the reference. All four PINNs are trained under the common protocol described in the text. Head errors are evaluated at the $23{,}600$ cell centroids. $\varepsilon_q$ is the relative $\ell^2$ flux error; $\varepsilon_{q,\infty}$ is the maximum of $|\hat{\mathbf q}-\mathbf q|$ at the cell centroids divided by the root-mean-square reference flux. The last column is the wall-clock training time on one NVIDIA A100 GPU.}
\label{tab:case3}
\begin{adjustbox}{max width=\textwidth}
\begin{tabular}{lcccccc}
\toprule
 & \multicolumn{3}{c}{Head} & \multicolumn{2}{c}{Flux} & \\
\cmidrule(lr){2-4}\cmidrule(lr){5-6}
PINN & RMSE (m) & $\varepsilon_\infty$ (m) & $\varepsilon_h$ & $\varepsilon_q$ & $\varepsilon_{q,\infty}$ & Time (h) \\
\midrule
Strong-form & $2.29$ & $7.65$ & $1.98\times10^{-2}$ & $1.53$ & $22.1$ & $1.67$ \\
Strong-form, domain decomposition & $2.77$ & $8.18$ & $2.40\times10^{-2}$ & $1.53$ & $23.3$ & $5.58$ \\
Strong-form, exact Dirichlet & $2.74$ & $6.35$ & $2.37\times10^{-2}$ & $2.92$ & $50.9$ & $1.65$ \\
HSF & $0.0252$ & $0.357$ & $2.18\times10^{-4}$ & $0.136$ & $5.52$ & $2.22$ \\
\bottomrule
\end{tabular}
\end{adjustbox}
\end{table}

\begin{figure}[!htbp]
    \centering
    \includegraphics[width=0.98\linewidth]{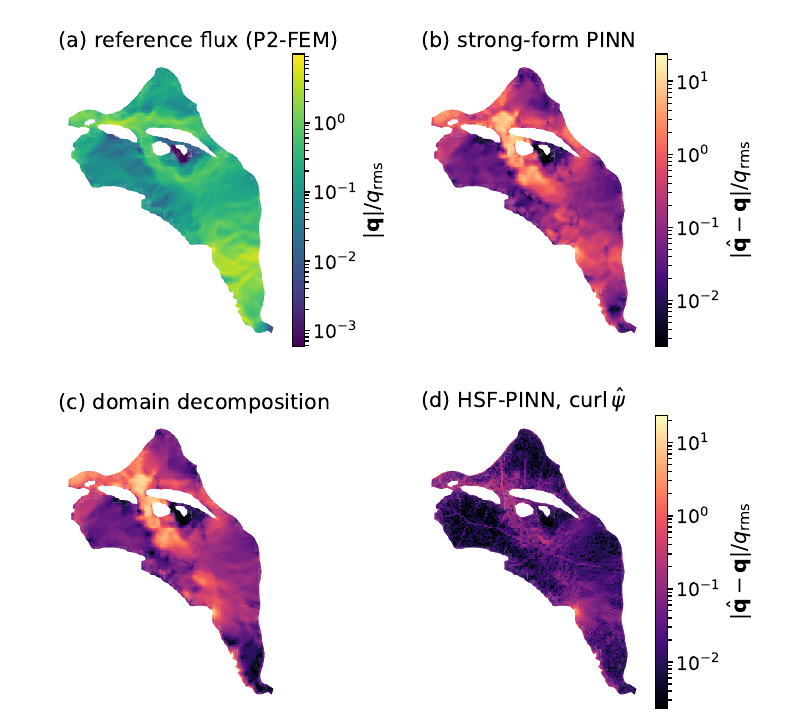}
    \caption{Case~3 Darcy flux. (a) Magnitude of the reference flux from the finite-element solution. Flux-error magnitudes $|\hat{\mathbf q}-\mathbf q|$ for (b) the strong-form PINN and (c) the domain-decomposed PINN, with $\hat{\mathbf q}=-\hat T\nabla\hat h$, and (d) the HSF-PINN, with $\hat{\mathbf q}=\operatorname{curl}\hat\psi$. All quantities are evaluated at the $23{,}600$ cell centroids and normalized by the root-mean-square reference flux magnitude $q_{\mathrm{rms}}$; (b)--(d) share one logarithmic color scale.}
    \label{fig:case3_flux}
\end{figure}

The HSF-PINN, whose loss measures the head error in the energy norm, reduces the RMSE by approximately two orders of magnitude. Its RMSE is $0.025$~m, about $90$ times smaller than that of the strong-form PINN. The maximum pointwise error is $0.36$~m and occurs at the small void in the low-transmissivity zone near the center of the domain (Fig.~\ref{fig:case3_head}d).

Figure~\ref{fig:case3_flux} compares the predicted Darcy fluxes. For the strong-form and domain-decomposed PINNs, the flux is computed as $-\hat T\nabla\hat h$, where $\hat T=\exp(\hat y)$. For the HSF-PINN, the flux is $\operatorname{curl}\hat\psi$. All methods are evaluated using the same $\hat T$. The relative $\ell^2$ flux errors are $1.53$, $1.53$, $2.92$, and $0.14$ for the strong-form, domain-decomposed, exact-Dirichlet, and HSF-PINNs, respectively. The strong-form PINN flux errors are concentrated in high-transmissivity zones: the $10\%$ of cells with the highest transmissivity account for $90\%$ of its squared flux error ($15\%$ for the HSF-PINN), and its root-mean-square flux magnitude in these cells is about five times that of the reference. The HSF-PINN reduces the relative $\ell^2$ flux error by approximately an order of magnitude.


\section{Discussion and Conclusions}\label{sec:discussion}

\subsection{Two biases and two remedies}
Our three cases demonstrate two mechanisms that limit PINNs for strongly heterogeneous aquifers. The first concerns representation of the parameter field. Under gradient descent, a conventional fully connected network learns the large-scale components of the parameter field first, and its error grows steeply as the correlation length decreases. The multi-scale network with learnable Fourier features reduces this error growth while maintaining a comparable number of parameters. In the forward problem, errors in the parameter network propagate directly to the head because the PINN losses evaluate $\hat y$ at arbitrary collocation points. The strong-form loss additionally requires the gradient of $\hat y$, so noise in the estimated parameter field can further complicate training.

The second mechanism concerns the loss formulation. Even with an accurate $\hat y$, the strong-form residual weights a head error of wavenumber $k$ approximately in proportion to $k^4$ (Eq.~\eqref{eq:mode_weights}). When the head network cannot resolve the fine-scale curvature imposed by a rough $y$ field, minimizing the residual can offset part of the unresolved fine-scale residual with large-scale head errors, to which the loss is much less sensitive. The HSF-PINN addresses this limitation by changing the loss. Because mass conservation and all boundary conditions are imposed by construction, its loss contains only the Darcy-law residual and decomposes into the energy-norm head error and a weighted flux error. Consequently, a head error of wavenumber $k$ is weighted in proportion to $k^2$.

\subsection{Limitations}
The present formulation and tests have several limitations.
\begin{itemize}
  \item \emph{Sources and sinks.} The HSF-PINN as formulated requires $\nabla\cdot\mathbf q=0$. Areal recharge or distributed pumping with rate $f$ can be included by writing $\mathbf q=\operatorname{curl}\psi+\mathbf q_f$, where $\mathbf q_f$ is a fixed particular flux satisfying $\nabla\cdot\mathbf q_f=f$. The flux error then remains divergence-free with zero normal component on $\Gamma_N$. Point wells require a singular particular solution, such as the Thiem solution. These will be considered in our future work.

  \item \emph{Dimension dependence and storage.} The present method uses a scalar stream function and therefore applies directly only in two dimensions, although many regional groundwater models are two-dimensional or layered. An extension to three dimensions is possible in principle by introducing a vector potential $\mathbf A$ and writing $\mathbf q=\nabla\times\mathbf A$. Like the scalar stream function, which is defined only up to an additive constant, $\mathbf A$ is defined only up to the gradient of an arbitrary scalar function. For transient flow, the mass-balance equation becomes $S\,\partial_t h+\nabla\cdot\mathbf q=0$. If the storage coefficient $S$ does not vary in time, this equation states that the space--time field $(\mathbf q,Sh)$ has zero divergence. It can therefore be represented using a space--time curl. Neither the three-dimensional nor the transient extension was implemented or tested in this study.

  \item \emph{Weighting of flux errors.} The HSF loss weights flux errors by $K^{-1}$, so a given flux error contributes less in high-conductivity zones. These zones contain preferential flow paths that control solute transport. When the predicted flux is used for transport calculations, its accuracy in high-transmissivity zones should therefore be assessed separately.
  
\end{itemize}

\subsection{Outlook and conclusions}
An important extension of this work is site-specific inversion from sparse and potentially noisy observations. In Cases~2 and~3, the multi-scale learnable Fourier feature network successfully represented head and stream-function fields whose spectra were not known in advance. Their ability to represent an unknown conductivity field during inversion task nevertheless remains to be established. Head observations can be assimilated into the HSF-PINN through an additional
data-misfit term without changing its underlying formulation, although the weighting of this term and its effect on training require further investigation. Moreover, when conductivity is inferred from noisy observations, Bayesian or randomized PINNs provide frameworks for inverse uncertainty
quantification~\cite{yang2021b, zong2025randomized}. Integrating this framework with the
proposed multiscale parameter representation and HSF formulation offers a
coherent direction for site-specific inverse uncertainty quantification.

In conclusion, PINN errors on strongly heterogeneous aquifers arise from two sources that intensify as the correlation length decreases: spectral bias in the network representing the parameter field and frequency error bias in the strong-form residual. A multi-scale network with learnable Fourier features addresses the former, while the head--stream function formulation addresses the latter by measuring the head error in the energy norm. Together, these methods enabled an accurate PINN solution of the strongly heterogeneous, field-scale Hanford Site model, achieving a head RMSE of $0.025$~m compared to standard PINN of $2.29$~m.


\acknowledgments
This work was partially performed and drafted as part of Yifei Zong's Ph.D. research at the University of Illinois Urbana-Champaign under the supervision of Alexandre M. Tartakovsky.  Following his appointment at Zhengzhou University, the rest of the work was performed and the manuscript was prepared for publication. Alexandre M. Tartakovsky's contribution after completion of the doctoral research was limited to editorial comments on the manuscript.

\section*{Conflict of Interest Statement}
The authors declare no conflicts of interest relevant to this study.

\section*{Open Research}
The codes used in this study, including the multi-scale learnable Fourier feature network, the strong-form and HSF-PINNs, the scripts for three numerical case studies and data are available at \url{https://github.com/geekyifei/PINN_Darcy_multiscale}. 

\bibliography{reference}

\appendix

\section{Width dependence of the empirical NTK}

We examine the sensitivity of the empirical NTK to random initialization and
network width $W$, providing an initialization check for the finite-width NTK
interpretation used in Section~\ref{sec:ntk_numerical_example}. For each width,
we drew 30 independent initializations and computed the coefficient of variation
of the largest eigenvalue,
\begin{align}
    \operatorname{CV}(\lambda_1)
    =\frac{\operatorname{std}(\lambda_1)}
           {\operatorname{mean}(\lambda_1)}.
\end{align}
If the empirical NTK concentrates with increasing width, the relative
fluctuations of its eigenvalues should decrease. We therefore compare the
observed decay of $\operatorname{CV}(\lambda_1)$ with the characteristic
$W^{-1/2}$ concentration scaling.

\begin{table}[htbp]
\centering
\caption{Width dependence of the empirical NTK over 30 random initializations.
The coefficient of variation of the largest eigenvalue is consistent with
$W^{-1/2}$ concentration scaling, while the numerical rank increases only
modestly over the tested widths.}
\label{tab:ntk_width_concentration}
\begin{tabular}{cccccc}
\toprule
$W$ & $\operatorname{CV}(\lambda_1)$ & $1/\sqrt{W}$ &
$\operatorname{CV}(\lambda_1)\sqrt{W}$ & mean rank & rank std \\
\midrule
125  & 9.290\% & 8.944\% & 1.039 & 64.20 & 1.90 \\
250  & 6.309\% & 6.325\% & 0.998 & 65.80 & 1.49 \\
500  & 5.081\% & 4.472\% & 1.136 & 66.93 & 1.01 \\
1000 & 3.319\% & 3.162\% & 1.050 & 67.53 & 1.07 \\
2000 & 1.895\% & 2.236\% & 0.848 & 68.23 & 1.10 \\
\bottomrule
\end{tabular}
\end{table}

A least-squares fit of $\log\operatorname{CV}(\lambda_1)$ against $\log W$
gives
\begin{align}
    \operatorname{CV}(\lambda_1)\propto W^{-0.551\pm0.049},
\end{align}
which is consistent with the theoretical exponent $-1/2$ within the stated
fitting uncertainty. Equivalently, the normalized values
$\operatorname{CV}(\lambda_1)\sqrt{W}$ remain close to unity, with a mean of
approximately $1.01$ and no clear systematic trend across the tested widths.

At $W=1000$, the width used in the main experiments, the leading eigenvalue has
a coefficient of variation of approximately $3.3\%$ across initializations. The
numerical rank has a standard deviation of $1.07$ modes and therefore remains
concentrated around its mean of $67.53$.

The mean numerical rank increases modestly from $64.20$ at $W=125$ to $68.23$
at $W=2000$. Its seed-to-seed variability remains small, with a standard
deviation of approximately one mode for $W\geq500$. Thus, the leading NTK
eigenvalue and the size of the numerically resolved subspace are only weakly
sensitive to initialization, although the absolute numerical rank retains a
gradual dependence on network width.

\section{Stream function}
In two dimensions, divergence-free Darcy flux $ \nabla\cdot\mathbf q =  0$ implies the existence of a scalar stream function $\psi$ on the simply connected domain such that
\begin{align}
    \mathbf q=\operatorname{curl}\psi
    :=\left(
        \frac{\partial\psi}{\partial x_2},
        -\frac{\partial\psi}{\partial x_1}
    \right).
    \label{eq:stream-function}
\end{align}
This representation conserves mass identically because
\begin{align}
    \nabla\cdot\operatorname{curl}\psi
    =\frac{\partial^2\psi}{\partial x_1\partial x_2}
    -\frac{\partial^2\psi}{\partial x_2\partial x_1}=0.
\end{align}

Let $s$ denote arc length along $\partial\Omega$, oriented so that $\Omega$
lies on the left, and let $\mathbf n=(n_1,n_2)$ be the outward unit normal.
The corresponding unit tangent is $\mathbf t=(-n_2,n_1)$, and hence
\begin{align}
    \frac{\partial\psi}{\partial s}
    =\nabla\psi\cdot\mathbf t
    =-n_2\frac{\partial\psi}{\partial x_1}
    +n_1\frac{\partial\psi}{\partial x_2}
    =\mathbf q\cdot\mathbf n.
    \label{eq:stream-normal-flux}
\end{align}
Thus, for an oriented curve from $\mathbf x_A$ to $\mathbf x_B$, with the
normal and tangent related as above,
\begin{align}
    \int_{\mathbf x_A}^{\mathbf x_B}
    \mathbf q\cdot\mathbf n\,\mathrm ds
    =\psi(\mathbf x_B)-\psi(\mathbf x_A).
\end{align}
The difference between two stream-function values therefore equals the net
discharge across any curve connecting them, with its sign determined by the
curve orientation.

\begin{figure}[!htb]
    \centering
    \begin{subfigure}[t]{0.45\textwidth}
        \centering
        \includegraphics[width=\linewidth]{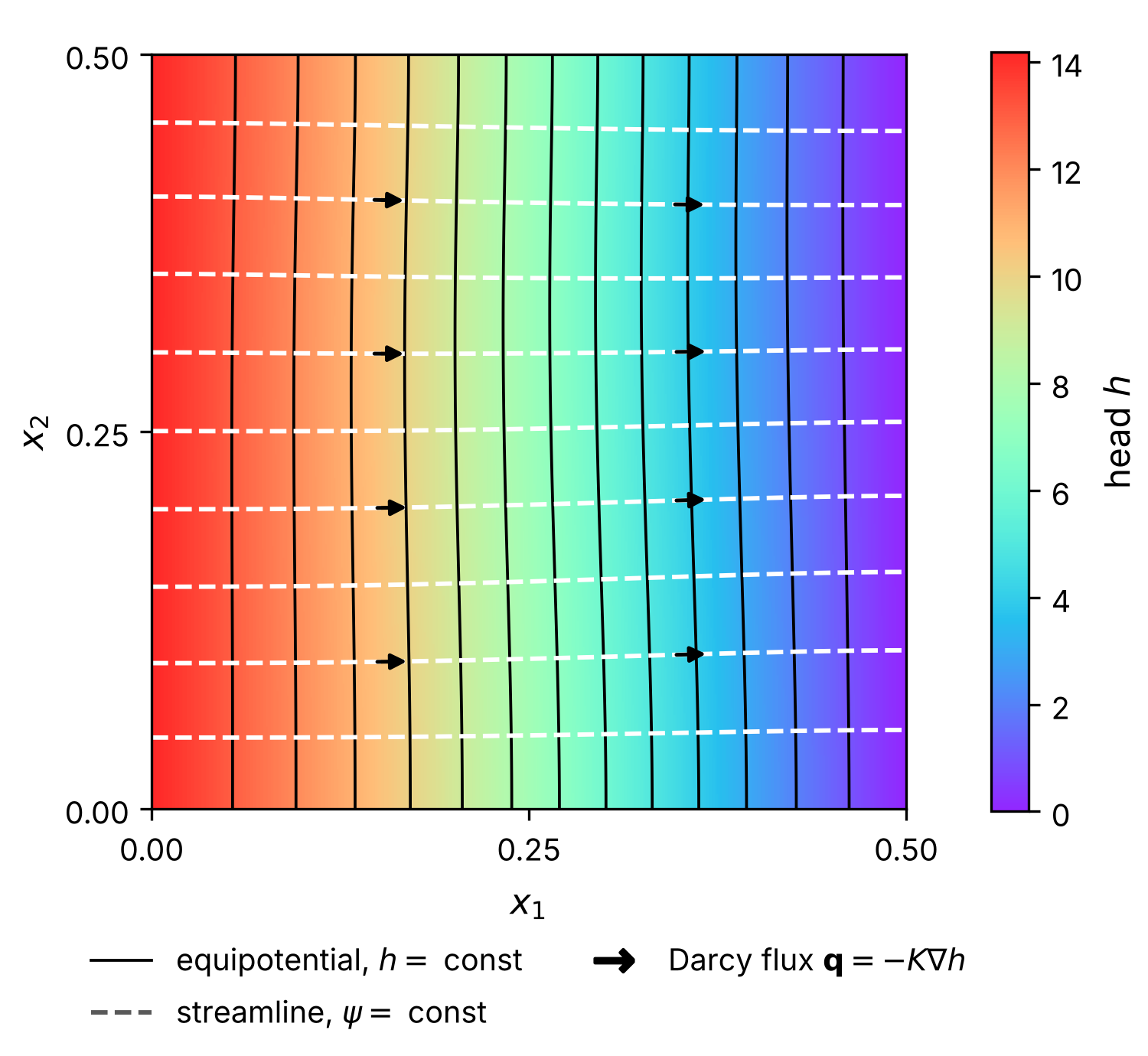}
        \caption{}
    \end{subfigure}\hfill
    \begin{subfigure}[t]{0.45\textwidth}
        \centering
        \includegraphics[width=\linewidth]{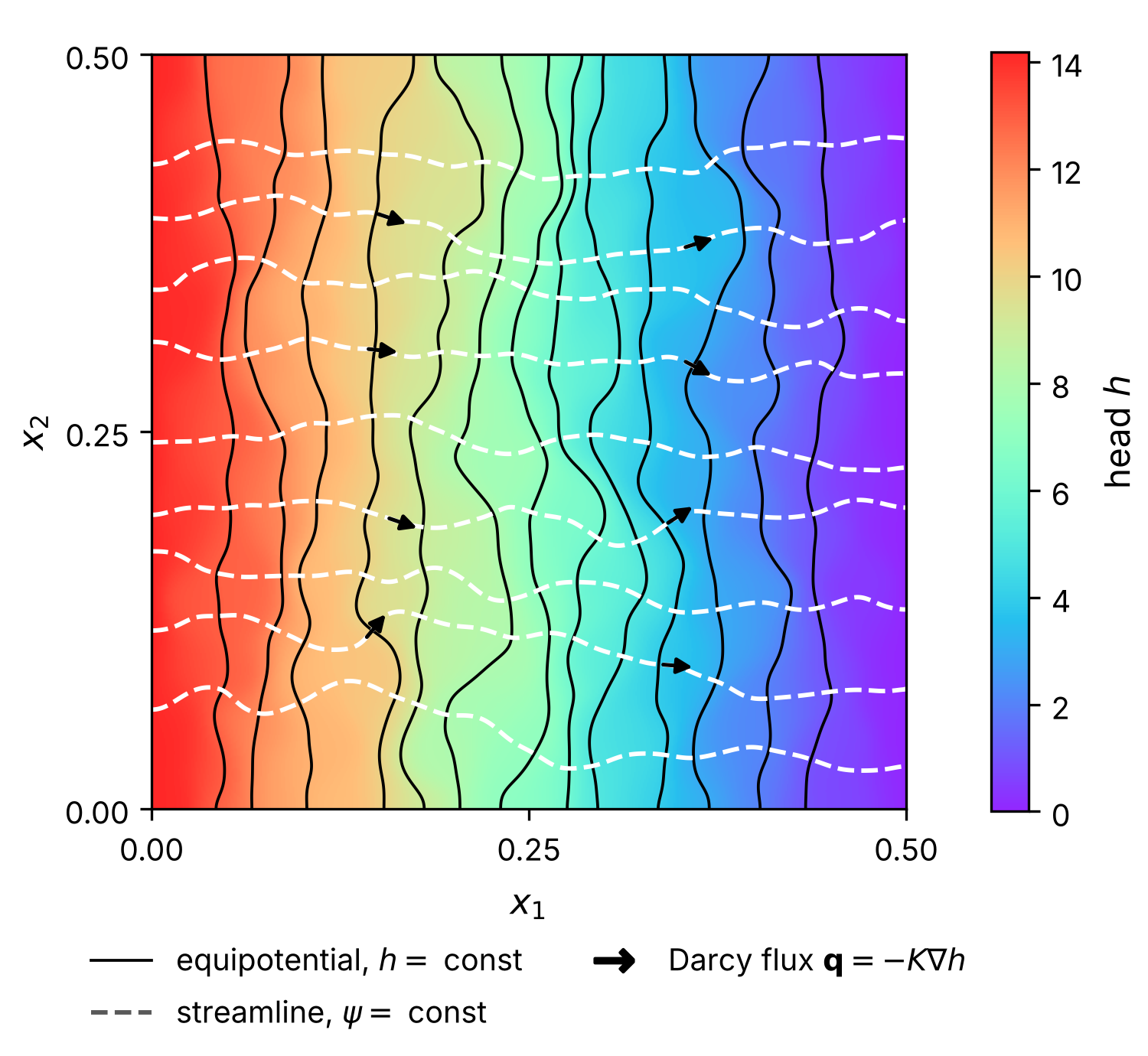}
        \caption{}
    \end{subfigure}
    \caption{Head, equipotentials (solid lines), and contours of the stream function (dashed lines), for the Case~2 reference solutions with (a) $\gamma=0.5$ and (b) $\gamma=0.02$. }
    \label{fig:appendix_head_streamline}
\end{figure}

On the Neumann boundary $\Gamma_N$, the prescribed condition $\mathbf q\cdot\mathbf n=-q_N$ becomes
$\partial\psi/\partial s=-q_N$. For a connected component $\Gamma_N^j$,
integration from a reference location $s_j$ gives Eq.~\eqref{eq:psi_bc}. The stream function on each Neumann-boundary component is therefore determined by the cumulative boundary flux up to a constant $c_j$. In particular, $\psi$ is constant along each connected no-flow wall, where $q_N=0$.
On $\Gamma_D$, the prescribed hydraulic head does not directly determine the normal flux and therefore provides no direct pointwise constraint on $\psi$. Figure~\ref{fig:appendix_head_streamline} shows equipotentials and streamlines for two of the Case~2 fields.

\section{Further discussion on the strong-form and HSF PINN losses}
\label{sec:hsf-pinn-appendix}

\subsection{Error decomposition and bounds of the HSF loss}
Write $\hat u=u+ e_u$ and $\operatorname{curl}\hat\psi=\mathbf q+ \boldsymbol e_q$, where $e_u$ and
$\boldsymbol e_q$ are the head and flux errors. The boundary constructions ensure that $e_u = 0$ on $\Gamma_D$, $\nabla\cdot \boldsymbol e_q=0$ in $\Omega$, and $\boldsymbol e_q \cdot\mathbf n=0$ on $\Gamma_N$. Using Darcy's law,
$\nabla u+K^{-1}\mathbf q=\mathbf 0$, the HSF integrand becomes
\begin{align}
  K\left|\nabla\hat u+K^{-1}\operatorname{curl}\hat\psi\right|^2
  =K|\nabla e_u|^2
  +2\nabla e_u\cdot\boldsymbol e_q
  +K^{-1}|\boldsymbol e_q|^2.
  \label{eq:hsf_expand}
\end{align}
The mixed term vanishes upon integration:
\begin{align}
  \int_\Omega\nabla e_u\cdot\boldsymbol e_q\,\mathrm d\mathbf x
  =\int_{\partial\Omega}e_u\,\boldsymbol e_q\cdot\mathbf n\,\mathrm ds
  -\int_\Omega e_u\,\nabla\cdot\boldsymbol e_q\,\mathrm d\mathbf x
  =0.
\end{align}
Consequently, the HSF loss decomposes into the following independent contributions:
\begin{align}
  \mathcal L_{\mathrm{HSF}}
  =\underbrace{
    \int_\Omega K^{-1}|K\nabla e_u|^2\,\mathrm d\mathbf x
  }_{\text{head-based flux error}}
  +\underbrace{
    \int_\Omega K^{-1}|\boldsymbol e_q|^2\,\mathrm d\mathbf x
  }_{\text{stream-function-based flux error}}.
  \label{eq:prager_synge}
\end{align}
with the given flux error contributes more strongly in low-conductivity regions.


\subsection{Frequency weighting of head errors}

The essential difference between the standard PINN and HSF-PINN losses can be understood by comparing head errors that have the same magnitude but different spatial scales. To make this comparison explicit, consider a sine-shaped head error
\begin{align}
    e_k(x)=a\sin(2\pi kx),
    \qquad k=\tfrac12,1,\tfrac32,\ldots,
\end{align}
where $k$ controls the spatial frequency and $2k$ is an integer, so that
$e_k(0)=e_k(1)=0$. Every such mode has the same $L^2$ error energy,
\begin{align}
    \int_0^1e_k^2\,\mathrm dx=\frac{a^2}{2},
\end{align}
regardless of $k$. Its slope and curvature are
\begin{align}
    e_k'=a(2\pi k)\cos(2\pi kx),
    \qquad
    e_k''=-a(2\pi k)^2\sin(2\pi kx).
\end{align}
After squaring and integrating, we obtain
\begin{align}
    \int_0^1(e_k')^2\,\mathrm dx
    =\frac{a^2}{2}(2\pi k)^2,
    \qquad
    \int_0^1(e_k'')^2\,\mathrm dx
    =\frac{a^2}{2}(2\pi k)^4.
    \label{eq:simple_mode_integrals}
\end{align}
For a heterogeneous conductivity field, the $K$-normalized strong-form residual is  $\mathcal R_L(e_k)=e_k''+y'e_k'$. Its squared residual is
\begin{align}
    \mathcal R_L(e_k)^2
    =(e_k'')^2+2y'e_k''e_k'+(y')^2(e_k')^2.
    \label{eq:mode_residual_exact}
\end{align}
To obtain a simple frequency comparison, we neglect the cross term and replace
$K$ and $(y')^2$ by their spatial averages. These approximations give
\begin{align}
    \int_0^1\mathcal R_L(e_k)^2\,\mathrm dx
    &\approx\frac{a^2}{2}
    \left[
        (2\pi k)^4+(2\pi k)^2\left\langle(y')^2\right\rangle
    \right],
    \nonumber\\
    \|e_k\|_E^2
    =\int_0^1K(e_k')^2\,\mathrm dx
    &\approx\frac{a^2}{2}\langle K\rangle(2\pi k)^2,
\end{align}
where $\langle\cdot\rangle$ denotes a spatial average. The HSF calculation
isolates its head contribution by setting the flux error
$\boldsymbol\tau=0$. The flux contribution then adds independently through
Eq.~\eqref{eq:prager_synge} and involves no derivative of
$\boldsymbol\tau$.

Dividing each loss by the common $L^2$ error energy $a^2/2$ gives the weight
assigned to a head error of fixed magnitude at frequency $k$:
\begin{align}
    W_{\mathrm{data}}(k)=1,
    \qquad
    W_{\mathrm{HSF},u}(k)
    \approx\langle K\rangle(2\pi k)^2,
    \qquad
    W_{\mathrm{res}}(k)
    \approx(2\pi k)^4
    +(2\pi k)^2\left\langle(y')^2\right\rangle .
    \label{eq:mode_weights}
\end{align}
These weights show that neither derivative-based loss treats all scales
equally. Both penalize fine-scale head errors more strongly than the data
misfit, but the strong-form residual can do so much more severely.

For example, the modes $k=1/2$ and $k=16$ differ in frequency by a factor of
$32$. In the curvature-dominated regime, where
$(2\pi k)^2\gg\langle(y')^2\rangle$, the corresponding strong-form weights
differ nominally by $32^4\approx1.05\times10^6$. The HSF head-energy weights
differ by only $32^2\approx1.02\times10^3$. The additional $(y')^2$ term in the
strong-form residual scales as $k^2$ and can reduce this contrast, particularly
for rough conductivity fields. These calculations are therefore scaling
estimates, not an exact diagonalization of the variable-coefficient residual
operator.

This difference helps explain the error patterns observed in
Section~\ref{sec:frequency_error_bias}. If the approximation cannot resolve the
fine-scale curvature required by the exact solution, the strong-form residual
retains an unresolved contribution. A broad head displacement can cancel part
of this residual while incurring a comparatively small residual penalty per
unit $L^2$ head error. Residual minimization can thus reduce the PDE residual
by introducing a large-scale head error. In contrast, the data-loss minimizer
keeps the head as close as possible in $L^2$, leaving its error mainly at the
unresolved fine scales.

The HSF loss changes this behavior in two ways. First, its mixed head--flux
term vanishes, so head and flux errors cannot offset one another through this
cancellation mechanism. Second, its $k^2$ head-energy weighting is less
frequency-selective than the curvature-dominated $k^4$ weighting. These
properties help explain why HSF-PINN training is less susceptible to
large-scale head drift, although they do not eliminate frequency-dependent
training behavior altogether.

\end{document}